\documentclass[a4paper,fleqn]{cas-dc}

\usepackage[authoryear]{natbib}
\usepackage{amsmath}
\usepackage{multirow}
\usepackage{algorithm}
\usepackage{algorithmic}
\usepackage{microtype}

\usepackage{tikz}
\definecolor{buildingROI}{HTML}{FFDB00}
\definecolor{semanticROI}{HTML}{A21123}
\newlength{\roiunit}
\newcommand{\comparisonpanel}[6]{%
  \begingroup
  \setlength{\roiunit}{\dimexpr\linewidth/#2\relax}%
  \begin{tikzpicture}
    \node[anchor=north west,inner sep=0pt,outer sep=0pt] at (0,0)
      {\includegraphics[width=\linewidth]{#1}};
    \begin{scope}[overlay,x=\roiunit,y=-\roiunit,
      roi/.style={draw=#3,line width=1.0pt,dash pattern=on 2.65pt off 1.55pt,
        preaction={draw=#4,line width=1.34pt,dash pattern=on 2.65pt off 1.55pt}}]
      \foreach \panelleft in {#5}{#6}
    \end{scope}
  \end{tikzpicture}%
  \endgroup
}
\newcommand{\compareROI}[4]{%
  \draw[roi] (\panelleft+#1,#2) rectangle (\panelleft+#3,#4);
}
\ExplSyntaxOn
\AddToHook{env/keywords/after}{\box_gset_wd:Nn \g_stm_key_box {0pt}}
\ExplSyntaxOff

\DeclareRobustCommand{\trackname}[1]{\textnormal{\textsc{#1}}}

\begin{document}
\hypersetup{linkcolor=blue!70!black,citecolor=blue!70!black}
\let\WriteBookmarks\relax
\def\floatpagepagefraction{1}
\def\textpagefraction{.001}

\shorttitle{TRACE: Adaptive Multi-Track Verification for Zero-Tuning OVCD}
\shortauthors{Z. Yang et al.}

\title[mode=title]{TRACE: Adaptive Multi-Track Verification for Zero-Tuning Open-Vocabulary Remote Sensing Change Detection}

\author[1]{Zongyu Yang}
\author[1]{Haitao Li}
\author[2]{Li Yan}
\author[1]{Yi Yang}
\cormark[1]
\author[1]{Haozhu Kong}
\author[1]{Haiyan Gu}

\affiliation[1]{organization={Chinese Academy of Surveying and Mapping},
                city={Beijing},
                postcode={100036},
                country={China}}

\affiliation[2]{organization={School of Geodesy and Geomatics, Wuhan University},
                city={Wuhan},
                postcode={430079},
                country={China}}

\begin{abstract}
Remote sensing change detection is essential for monitoring dynamic changes in the Earth's surface. Advances in vision foundation models have enabled training-free open-vocabulary change detection (OVCD) using bi-temporal imagery and text prompts. However, existing methods often require dataset-specific parameter adjustment and apply fixed verification strategies across heterogeneous scenes. Variations in viewing geometry, object density, and land-cover morphology challenge the reliability of instance representations and can introduce spatial discrepancies between semantic and visual evidence. To address these challenges, we propose TRACE (Tri-track Regime-Adaptive Cross-temporal Evidence), a zero-tuning OVCD framework built on a single frozen Segment Anything Model 3 (SAM 3) backbone. A vocabulary-free Automatic Prior Selector (APS) characterizes the visual and geometric properties of model responses from unlabeled image pairs to jointly select a confidence threshold and a verification track for each query. TRACE adaptively verifies changes over footprint residuals for isolated objects, object regions for crowded or oblique structures, and land-cover patches for continuous targets. The latter two tracks share a regional evidence fusion mechanism that separately aggregates semantic gain and visual divergence, allowing spatially displaced cues to support the same change. For joint queries, cross-category semantic transition coupling further links spatially coincident gains and losses without additional image encoding. TRACE achieves state-of-the-art results across all five benchmarks without dataset-specific tuning and records the lowest peak GPU memory usage among the methods profiled.
\end{abstract}


\maketitle
\enlargethispage{-2.8\baselineskip}
\AddToHookNext{shipout/foreground}{%
  \put(1.75cm,-26.30cm){%
    \begin{minipage}[b]{\textwidth}
      \noindent\rule{2.8cm}{0.4pt}\\[3pt]
      {\footnotesize\raggedright
      \textsuperscript{*}Corresponding author.\\
      \textit{E-mail address:} \href{mailto:yangyi@casm.ac.cn}{yangyi@casm.ac.cn} (Y. Yang).%
      }
    \end{minipage}%
  }%
}

\section{Introduction}
\label{sec:intro}

\begin{figure}[pos=t]
\centering
\includegraphics[width=\columnwidth]{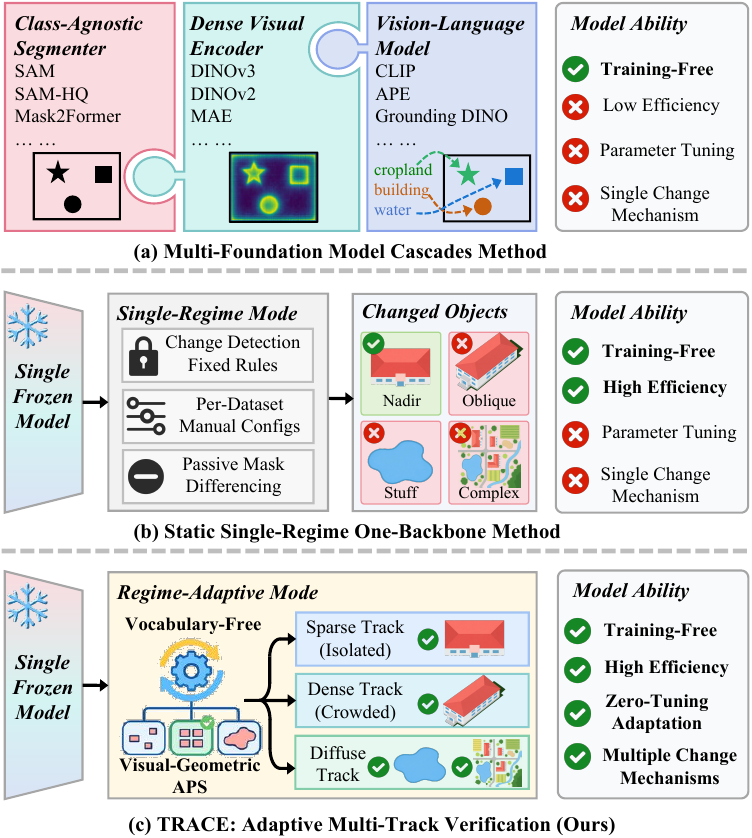}
\caption{Three paradigms for training-free open-vocabulary change detection. (a) Multi-model cascades distribute segmentation, matching, and recognition across separate foundation models. (b) Static single-model methods apply fixed verification rules and manual per-dataset configurations to a frozen backbone. (c) TRACE uses the vocabulary-free Visual-Geometric APS to select a confidence threshold and a verification track (\trackname{Sparse}, \trackname{Dense}, or \trackname{Diffuse}) for each query directly from unlabeled image pairs.}
\label{fig:paradigm}
\end{figure}

Monitoring land use and land cover changes is essential for assessing urban growth, managing natural resources, and evaluating disaster impacts \citep{hussain2013change,ban}. Repeated satellite and airborne observations document how natural processes and human activities reshape the Earth's surface, from individual building sites to entire river basins \citep{whucd,pekel2016water,imgdiff}. As observation archives expand and revisit cycles shorten, the same imagery must support diverse monitoring objectives that often evolve long after acquisition \citep{wulder2016landsat}---for instance, mapping new construction, shoreline shifts, or riparian vegetation loss along the same river corridor.

Conventional supervised change detection (CD) methods use convolutional networks or Transformers to identify binary or semantic transitions \citep{fcsiam,bit,changeformer,second,long2024hginet,kgdnet}. However, their scope is bounded by training annotations, and differences in class definitions and granularity limit label reuse across applications \citep{zermatten2025transferable}. Extending a detector to new targets typically requires additional annotation and retraining. Advances in vision foundation models and language-guided interpretation \citep{clip,remoteclip,rsfmsurvey} have therefore spurred \emph{training-free open-vocabulary change detection} (OVCD), which localizes where a text-queried category appeared or disappeared between two co-registered images without task-specific training \citep{dynamicearth}.

Early training-free OVCD pipelines distribute semantic recognition, mask generation, and cross-temporal comparison across multiple foundation models (Fig.~\ref{fig:paradigm}a) \citep{dynamicearth,opendpr,adaptovcd}. This modular design allows recognition to precede or follow change localization. In either case, later stages depend on the regions identified earlier, so missed targets or inaccurate boundaries can affect the final change map. The memory cost of running several models also motivates the use of a shared backbone.

Segment Anything Model~3 (SAM\,3) \citep{sam3} unifies text-conditioned instance masks, dense semantic predictions, and visual features within one backbone, enabling single-model detectors such as OmniOVCD \citep{omniovcd} and SegEarth-OV3 (JIPS) \citep{segearthov3} (Fig.~\ref{fig:paradigm}b). Two decisions remain. The confidence threshold determines which proposals enter verification, and the spatial unit determines which pixels contribute to each comparison across dates. These methods typically use fixed verification rules and may require manual threshold adjustment as imaging conditions or target distributions change. We distinguish \emph{training-free} inference, which requires no task-specific training, from \emph{zero-tuning} deployment, which also requires no manual hyperparameter adjustment across datasets.

The appropriate spatial unit depends on viewing geometry, object density, and land-cover morphology. An isolated roof may appear as a single mask at one date and several masks at the other, even though their combined footprint remains unchanged. In crowded neighborhoods, adjacent roofs may merge into a single mask \citep{lee2026calibration}. In oblique views, parallax displaces roofs relative to their facades \citep{weir2019spacenet,s2looking}. For a new building, semantic gain may peak on the roof while the largest visual difference occurs along the facade. Both cues support the same change despite their spatial separation. For continuous land cover, instance masks may omit entire patches of vegetation, while seasonal variation alters the appearance of unchanged areas \citep{silveira2019phenology}. Lowering a confidence threshold can recover weak proposals but cannot determine the spatial extent over which these cues should be compared.

We propose \textbf{TRACE} (\textbf{T}ri-track \textbf{R}egime-\textbf{A}daptive \textbf{C}ross-temporal \textbf{E}vidence), a zero-tuning framework built on a single frozen SAM\,3 backbone (Fig.~\ref{fig:paradigm}c). The spatial distribution of SAM\,3 responses indicates how reliably instance masks represent a queried target. Strong responses outside the masks suggest incomplete coverage, while mask size and density help distinguish isolated objects from clusters. Using these cues from unlabeled image pairs, a vocabulary-free Automatic Prior Selector (APS) selects a proposal confidence threshold and a verification track for each query. TRACE verifies footprint residuals for isolated objects, object regions for crowded or oblique structures, and land-cover patches for continuous targets. The latter two tracks aggregate semantic gain and visual divergence separately within each region, allowing spatially displaced cues to support the same change. For joint queries, a gain in one class can also help localize a loss in another at the same site.

Our contributions are threefold.
\begin{itemize}
\item \textbf{Zero-tuning single-model OVCD framework.} We propose TRACE, a training-free framework that uses a single frozen SAM\,3 backbone and the same settings across all five benchmarks. TRACE achieves state-of-the-art F1 scores on each benchmark, with the lowest peak GPU memory usage among the methods profiled ($4.13\,\mathrm{GiB}$).
\item \textbf{Vocabulary-free Automatic Prior Selector.} APS measures response leakage, geometric regularity, scene occupancy, and instanceability on unlabeled image pairs. It selects a confidence threshold and a verification track once per query for the entire collection, without predefined mappings from categories to tracks, validation labels, dataset identifiers, or sensor metadata. Its decisions agree across disjoint splits of each benchmark.
\item \textbf{Regime-adaptive tri-track verification.} The \textsc{Sparse} track verifies footprint residuals directly. The \textsc{Dense} and \textsc{Diffuse} tracks apply Regional Evidence Fusion to object regions and land-cover patches, respectively. Within each candidate, this shared mechanism averages semantic gain and visual divergence separately to accommodate spatial offsets between the two cues. For joint queries, Geography-Aware Multi-Concept Transition Coupling (GeoMTC) links spatially coincident gains and losses across classes without additional image encoding.
\end{itemize}

Section~\ref{sec:related} reviews remote sensing change detection, open-vocabulary recognition and segmentation, and training-free OVCD. Section~\ref{sec:method} presents TRACE. Section~\ref{sec:experiments} reports building and semantic change detection results, ablation studies, routing robustness, and computational efficiency. Section~\ref{sec:discussion} discusses how proposal selection interacts with verification, when cross-category evidence helps, and where TRACE remains limited. Section~\ref{sec:conclusion} concludes the paper.

\section{Related Work}
\label{sec:related}

\subsection{Remote Sensing Change Detection}
Binary CD locates changes between two dates. Supervised methods compare multi-scale features in Siamese networks \citep{fcsiam} or model long-range spatial and temporal dependencies with Transformers, as in BIT and ChangeFormer \citep{bit,changeformer}. Semantic CD also identifies the land-cover classes before and after a change \citep{second,long2024hginet,kgdnet}. Recent approaches draw on visual foundation models \citep{ban,samcd}, video representations \citep{change3d}, and vision--language models \citep{changeclip,rcd}. Other studies have also extended open-vocabulary segmentation to change detection through task-specific adaptation \citep{seg2change}.

Unsupervised methods derive change evidence directly from image pairs. Classical methods use spectral differences or multivariate transformations \citep{imgdiff,cva,irmad}, followed by thresholding or clustering \citep{otsu,pcakmeans}. Slow feature analysis and deep change vector analysis extend this comparison to learned representations \citep{isfa,dsfa,dcva}. At the object level, AnyChange \citep{anychange} compares features in the latent space of SAM \citep{sam} and accepts point prompts. When users supply only a category name, they provide no spatial cue. The detector must then determine which regions, if any, correspond to the named category at each date.

\subsection{Open-Vocabulary Recognition and Segmentation in Remote Sensing}
Open-vocabulary recognition and segmentation address this localization problem by linking language to visual features at different spatial scales \citep{rsfmsurvey}. CLIP \citep{clip} aligns images and text in a shared embedding space, and RemoteCLIP \citep{remoteclip} extends this alignment to overhead imagery. Grounding DINO \citep{groundingdino} localizes objects with bounding boxes, while SkySense-O \citep{skysenseo} supports open-world recognition and localization in remote sensing scenes. Mapping the extent of a land-cover class requires pixel-level predictions. Open-vocabulary segmentation methods obtain these predictions by refining CLIP features \citep{segearthov}, incorporating dense features from DINOv3 \citep{dinov3,dinosoars}, or combining optical and radar observations \citep{mmovseg}.

For a single text prompt, SAM\,3 \citep{sam3} estimates concept presence, delineates individual instances, and predicts a dense semantic map. Disagreement between these predictions can help explain apparent changes across dates. For example, an instance mask for water that falls short of a riverbank on one date can suggest a shoreline shift. If the dense map still indicates water and visual features along the bank remain stable, incomplete mask coverage is a more plausible explanation. Verifying a change therefore requires assessing whether other evidence supports the apparent difference in extent.

\subsection{Training-Free Open-Vocabulary Change Detection}
Training-free OVCD methods combine semantic localization with cross-temporal verification using pretrained models. They differ in when they introduce the text query and how they verify candidate changes.

\textbf{Multi-model approaches.} Early work combined segmentation and CLIP-based recognition for building CD \citep{ucdscm}. DynamicEarth \citep{dynamicearth} distinguishes two ways to introduce category information. Mask--Compare--Identify (M-C-I) localizes candidate changes before assigning categories, whereas Identify--Mask--Compare (I-M-C) locates the queried category at each date before comparing its extent. In the former pipeline, a missed change cannot be recovered by a better classifier. In the latter, a missed detection at one date can itself appear as a change.

OpenDPR \citep{opendpr} improves category assignment by matching change proposals to visual prototypes derived from diffusion-generated images. AdaptOVCD \citep{adaptovcd} instead uses scene statistics to align image radiometry and adapt the threshold for feature differences, then filters candidates using semantic and spatial evidence.

\textbf{Single-model approaches.} OmniOVCD \citep{omniovcd} and JIPS \citep{segearthov3} both use SAM\,3 but differ in how they assess instance coverage. OmniOVCD fuses instance masks, semantic predictions, and concept presence. For each connected component, it checks whether any component at the other date covers a sufficient fraction of its area, repeating the test in both directions. JIPS measures instance coverage against a dilated mask to accommodate small displacements. It also applies Otsu's method \citep{otsu} to a pixel-level change score derived from class probabilities and visual feature differences. A change must pass both tests.

Multi-model cascades combine specialized models for localization and recognition, but errors can propagate between stages. Single-model methods reduce computation by sharing features, yet typically apply the same verification rule across queries. Both approaches may require manual threshold adjustment on a new dataset. Adjusting the confidence threshold changes which proposals enter verification but leaves open the choice of spatial unit for comparison. A mask may span several adjacent roofs or cover only part of a land-cover patch. Even within a single building, semantic gain and visual divergence may peak at different locations in oblique views. Verifying categories independently can also miss spatially coincident gains and losses across classes. The challenge is to infer both a confidence threshold and an appropriate spatial unit for each query from unlabeled imagery while exploiting cross-category evidence when available.

\section{Methodology}
\label{sec:method}

\begin{figure*}[pos=t]
\centering
\includegraphics[width=\textwidth]{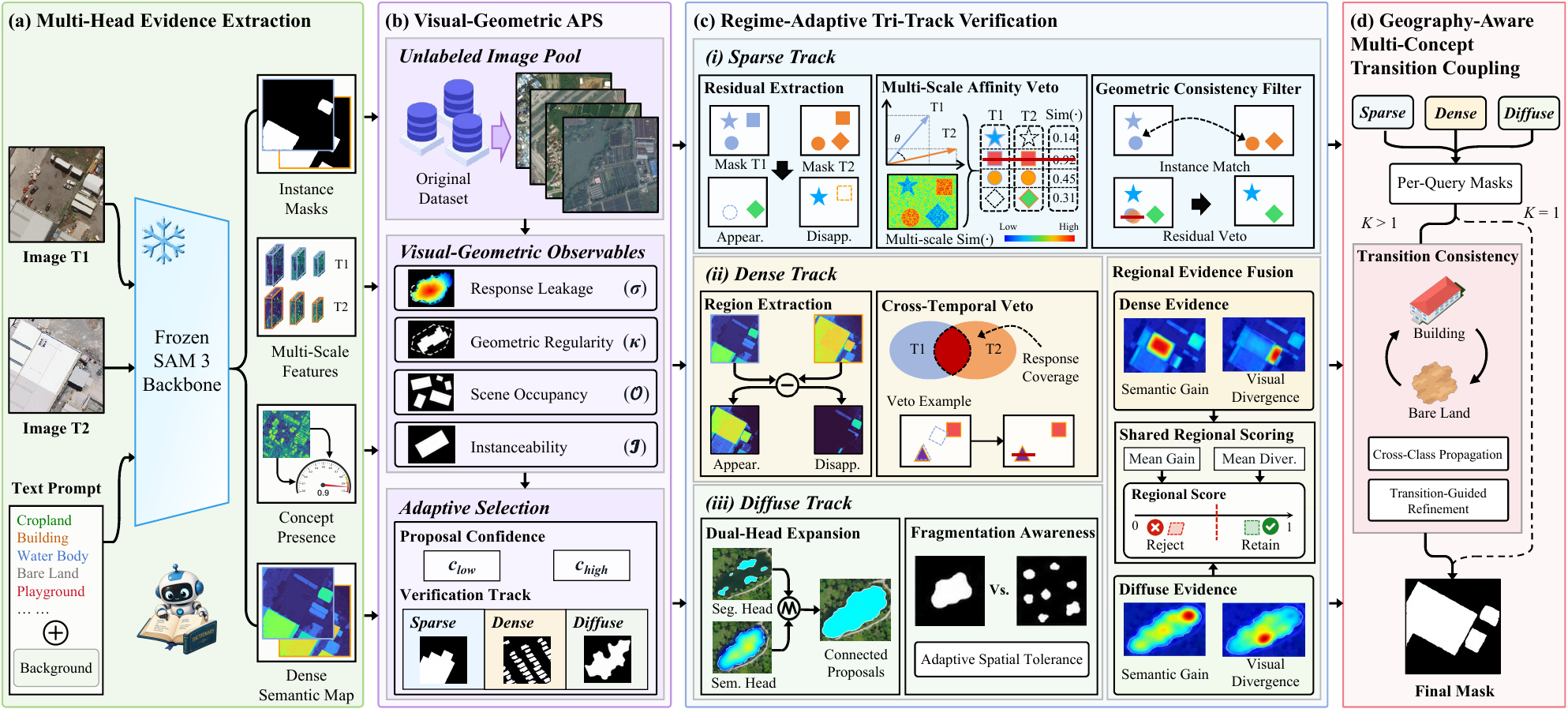}
\caption{Overview of TRACE. (a) Multi-Head Evidence Extraction provides semantic responses and visual features from a frozen SAM\,3 model. (b) Visual-Geometric APS estimates how well instance masks represent the query and selects a confidence threshold and a verification track. (c) The three tracks test semantic and visual evidence over footprint residuals (\trackname{Sparse}), object regions (\trackname{Dense}), or land-cover patches (\trackname{Diffuse}). (d) For joint queries, Geography-Aware Multi-Concept Transition Coupling relates gains in one class to spatially coincident losses in another.}
\label{fig:architecture}
\end{figure*}

\subsection{Problem Formulation and Framework Overview}
\label{sec:diagnosis}
Given a pair of co-registered remote sensing images, open-vocabulary change detection aims to locate where a category specified by a text query has appeared or disappeared. Let $\mathcal{X}=\{(I_1^{(m)},I_2^{(m)})\}_{m=1}^{M}$ denote a collection of $M$ image pairs, with $I_t^{(m)}\in\mathbb{R}^{3\times H\times W}$ at date $t\in\{1,2\}$. For $K$ text queries specifying the categories $\mathcal{Y}=\{y_1,\ldots,y_K\}$, TRACE predicts one binary change mask $M_k^{(m)}\in\{0,1\}^{H\times W}$ per pair and query. A pixel is positive if it belongs to the queried category at exactly one of the two dates. A transition between two queried categories can therefore contribute to both masks.

A discrepancy between two masks can indicate a genuine change or a difference in how the model delineates the same target. For example, a small displacement of a roof can produce a narrow residual even when the building is unchanged. Conversely, a change in vegetation may extend beyond both sets of instance masks. The central question is therefore which spatial unit can support a reliable comparison across dates.

For each query $y$, the Automatic Prior Selector (APS) uses responses to unlabeled pairs to select a confidence threshold and a verification track, $(c_y^*,\operatorname{Track}(y))=\mathcal{A}(\mathcal{X},y)$. The threshold controls which proposals enter verification. The track determines the spatial unit over which TRACE compares semantic and visual evidence (Fig.~\ref{fig:architecture}b--c). \textsc{Sparse} tests footprint residuals, \textsc{Dense} tests object regions, and \textsc{Diffuse} tests land-cover patches. For joint queries, Geography-Aware Multi-Concept Transition Coupling (GeoMTC) also examines whether gains and losses across classes coincide spatially.

Under the \emph{zero-tuning} protocol, model weights, candidate thresholds, and decision criteria remain fixed across datasets. APS selects one configuration per query from a subset of the collection and applies it to all $M$ pairs, without validation labels, dataset identifiers, or sensor metadata. When $M=1$, the sole pair supplies the evidence for selection.

\subsection{Multi-Head Evidence Extraction}
\label{sec:multihead}
For each category $y\in\mathcal{Y}$, the instance masks, concept presence, and dense semantic map from SAM\,3 \citep{sam3} describe where the target may occur (Fig.~\ref{fig:architecture}a). Mask geometry and the spatial distribution of responses guide track selection. Visual features provide a separate measure of whether the underlying scene has changed. During verification, TRACE encodes each image $I_t$ once and shares its feature pyramid $\mathbf{F}_t=\{F_t^{(l)}\}_{l=1}^{L}$ across queries. We omit the pair index $m$ for clarity.

\textbf{Instance-level evidence.} For object query $q$, let $z_{t,q}^{\mathrm{cls}}$ and $z_{t,q}^{\mathrm{mask}}$ denote its classification and mask logits. TRACE combines the classification score with the image-level concept presence probability $p_{t,y}^{\mathrm{pres}}=\operatorname{sigmoid}(z_{t,y}^{\mathrm{pres}})$ to obtain $p_{t,q}=\operatorname{sigmoid}(z_{t,q}^{\mathrm{cls}})\,p_{t,y}^{\mathrm{pres}}$. For either candidate threshold $h\in\{c_{\mathrm{low}},c_{\mathrm{high}}\}$, TRACE retains masks with $p_{t,q}>h$ and binarizes their pixel probabilities at $0.5$. We denote the retained masks by $\mathcal{M}_t(h)$ and their union by $U_t(h)$. To capture responses beyond this union, TRACE computes the confidence-weighted maximum over all $N_q$ object queries,
\begin{equation}
r_{t,y}(x)=\max_{1\le q\le N_q} p_{t,q}\,
\mathcal{U}\!\left[\operatorname{sigmoid}\!\left(z_{t,q}^{\mathrm{mask}}\right)\right](x),
\label{eq:query_field}
\end{equation}
where $\mathcal{U}$ denotes bilinear interpolation to the image grid.

\textbf{Pixel-level semantic evidence.} The semantic head produces a dense probability map $S_{t,y}^{\mathrm{sem}}=\operatorname{sigmoid}(\mathcal{U}[z_{t,y}^{\mathrm{sem}}])$. This map can indicate the presence of a category beyond the extent of individual proposals. TRACE uses it to refine foreground regions for discrete objects and to recover portions of continuous land cover omitted by the instance masks.

\textbf{Cross-temporal visual evidence.} At each pyramid level $l$, TRACE computes the cosine similarity $s_l$ between feature vectors at corresponding locations in $F_1^{(l)}$ and $F_2^{(l)}$. With $s_l^+=\max(s_l,0)$, the multi-scale and deepest-level similarities are
\begin{equation}
\begin{aligned}
S_{\mathrm{ms}} &= \frac{1}{L}\sum_{l=1}^{L}\mathcal{U}[s_l^+],\\
S_{\mathrm{deep}} &= \mathcal{U}[s_L^+].
\end{aligned}
\label{eq:sdeep}
\end{equation}
The discrete tracks use $S_{\mathrm{ms}}$ for structural correspondence, while the \textsc{Diffuse} track uses $S_{\mathrm{deep}}$ to assess land-cover persistence. For transition-energy gating, TRACE first interpolates the deepest feature vectors to the image grid and then computes their normalized cosine distance,
\begin{equation}
F_{\mathrm{deep}}(x)=\frac{1-\cos\!\bigl(\widehat F_1(x),\widehat F_2(x)\bigr)}{2},
\label{eq:deep_divergence}
\end{equation}
where $\widehat F_t=\mathcal{U}[F_t^{(L)}]$.

\subsection{Visual-Geometric Automatic Prior Selector}
\label{sec:aps}
\begin{figure*}[pos=t]
\centering
\includegraphics[width=0.95\textwidth]{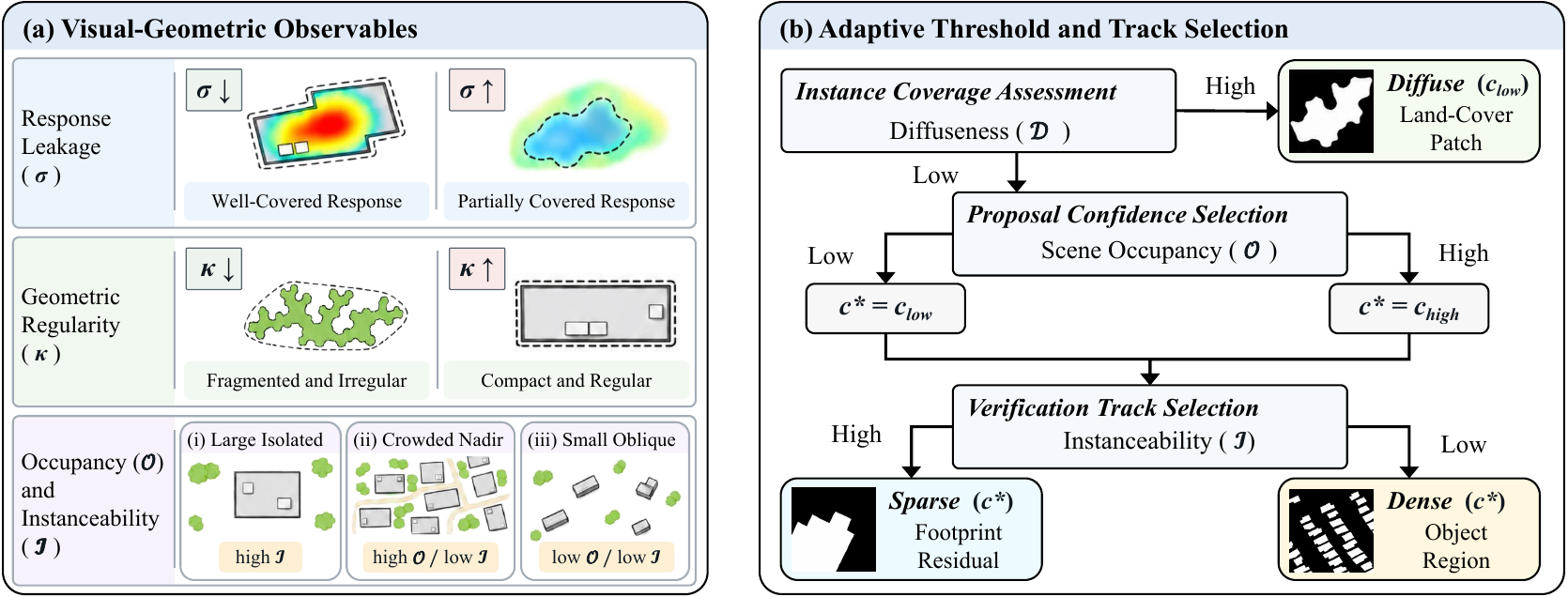}
\caption{Visual-Geometric APS. (a) The four observables describe how well instance masks cover the response, how regular their footprints are, and how their size and density affect scene occupancy and instanceability. (b) APS first identifies diffuse responses. For discrete targets, occupancy at $c_{\mathrm{low}}$ determines the confidence threshold $c^*$, and instanceability at $c^*$ determines the track.}
\label{fig:aps_observables_routing}
\end{figure*}

APS assesses how well instance masks cover the query response, then selects a confidence threshold and a verification track for the collection (Fig.~\ref{fig:architecture}b). Selection is vocabulary-free because it depends on the observed responses without a predefined mapping from category names to tracks.

\subsubsection{Visual-Geometric Observables}
APS probes each query at $c_{\mathrm{low}}$ and $c_{\mathrm{high}}$ to measure four visual-geometric observables across both dates (Fig.~\ref{fig:aps_observables_routing}a). If the initial sample contains too few valid proposals, APS probes additional unlabeled pairs from the same collection. Let $N_{\mathrm{im}}$ denote the total number of images probed, counting both dates, and $\mathcal{P}_h$ the set of valid proposals at threshold $h$ across these images.

\textbf{Response leakage.} A confidence threshold may exclude masks even where the model responds strongly to the query. For leakage estimation, we include both images of each probe pair with at least one valid proposal at $c_{\mathrm{low}}$ on either date. Let $\mathcal{V}$ index these images and $r_i^+$ denote the nonnegative response of image $i$ after background subtraction. The fraction of response outside the union of retained masks is
\begin{equation}
\sigma_h=1-
\frac{\sum_{i\in\mathcal{V}}\sum_{x\in U_i(h)}r_i^+(x)}
     {\sum_{i\in\mathcal{V}}\sum_x r_i^+(x)+\epsilon},
\label{eq:spillover}
\end{equation}
where $\epsilon$ prevents division by zero. We denote the leakage measured at $c_{\mathrm{low}}$ and $c_{\mathrm{high}}$ by $\sigma_{\mathrm{low}}$ and $\sigma_{\mathrm{high}}$, respectively. High leakage even at $c_{\mathrm{low}}$ indicates that the masks leave substantial responses uncovered.

\textbf{Geometric regularity.} High leakage at the stricter threshold can also arise from weak detections of compact objects. To help distinguish these objects from irregular land-cover patches, APS combines the solidity and circularity of each proposal $p$,
\begin{equation}
\kappa=\operatorname{median}_{p\in\mathcal{P}_{c_{\mathrm{low}}}}
\left(\frac{|p|}{|\operatorname{Hull}(p)|}
       \frac{4\pi|p|}{\operatorname{Perim}(p)^2}\right),
\label{eq:compactness}
\end{equation}
where $|p|$ denotes area, $\operatorname{Hull}(p)$ the convex hull, and $\operatorname{Perim}(p)$ the perimeter. Compact, convex masks yield larger values of $\kappa$.

\textbf{Scene occupancy and instanceability.} Let $\tilde a_h$ be the median mask area as a fraction of image area and $n_h=|\mathcal{P}_h|/N_{\mathrm{im}}$ the mean number of valid proposals per image. We map proposal size and sparsity to dimensionless scores using fixed reference scales $a_0=0.01$ and $n_0=10$,
\begin{equation}
A_h=\frac{\tilde a_h}{\tilde a_h+a_0},\qquad
P_h=\frac{n_0}{n_0+n_h}.
\label{eq:size_sparsity}
\end{equation}
These quantities define two complementary statistics,
\begin{equation}
\mathcal{O}(h)=A_h(1-P_h),\qquad
\mathcal{I}(h)=A_hP_h.
\label{eq:instanceability}
\end{equation}
The identity $\mathcal{O}(h)+\mathcal{I}(h)=A_h$ makes the role of proposal density explicit. At a fixed mask scale, more proposals increase $\mathcal{O}$, a proxy for foreground extent, and decrease $\mathcal{I}$, a proxy for the suitability of individual footprints for comparison. Large, infrequent proposals yield high $\mathcal{I}$, whereas small proposals keep both scores low. These statistics describe the proposal distribution and do not require reference boundaries.

\subsubsection{Adaptive Threshold and Track Selection}
Figure~\ref{fig:aps_observables_routing}b shows how APS uses the four observables to select a threshold and a track. The cutoff $\tau$ for diffuseness and the shared cutoff $\tau_{\mathrm{inst}}$ for occupancy and instanceability remain fixed across queries and datasets. We omit the query subscript on $c^*$ below.

\textbf{Instance Coverage Assessment.} Substantial leakage at $c_{\mathrm{low}}$ indicates that even permissive proposal selection leaves part of the response uncovered. Leakage at $c_{\mathrm{high}}$ is more ambiguous because the stricter threshold can also discard weak detections of discrete objects. APS combines these observations into a diffuseness score,
\begin{equation}
\mathcal{D}(y)=\max\bigl\{\sigma_{\mathrm{low}},\,
\sigma_{\mathrm{high}}(1-\kappa)[1-\mathcal{I}(c_{\mathrm{low}})]\bigr\}.
\label{eq:diffuse_rule}
\end{equation}
The product discounts high-threshold leakage when either regular shapes or high instanceability favor a discrete interpretation. Taking the maximum preserves the evidence of under-coverage already observed at $c_{\mathrm{low}}$. If $\mathcal{D}(y)\ge\tau$, APS selects \textsc{Diffuse} at $c_{\mathrm{low}}$ so that semantic patches can supplement the retained proposals. The remaining decisions apply only to discrete targets.

\textbf{Proposal Confidence Selection.} When the estimated foreground extent is small, discarding a weak proposal can remove a substantial fraction of the available support. APS therefore uses occupancy before stricter filtering, $\mathcal{O}_{\mathrm{low}}=\mathcal{O}(c_{\mathrm{low}})$, to select
\begin{equation}
c^*=\begin{cases}
c_{\mathrm{low}}, & \mathcal{O}_{\mathrm{low}}<\tau_{\mathrm{inst}},\\
c_{\mathrm{high}}, & \text{otherwise}.
\end{cases}
\label{eq:conf_rule}
\end{equation}

\textbf{Verification Track Selection.} Changing the threshold can alter the number and size distribution of the retained masks. For discrete targets, APS therefore selects the track using instanceability at the chosen threshold,
\begin{equation}
\operatorname{Track}(y)=\begin{cases}
\textsc{Sparse}, & \mathcal{I}(c^*)\ge\tau_{\mathrm{inst}},\\
\textsc{Dense}, & \text{otherwise}.
\end{cases}
\label{eq:track_rule}
\end{equation}
At the same confidence threshold, large isolated footprints favor \textsc{Sparse}, which localizes change within the parts that differ across dates. Smaller or more crowded proposals favor \textsc{Dense}, which evaluates whole object regions.

\subsection{Regime-Adaptive Tri-Track Verification}
\label{sec:delineation}
A mask discrepancy can arise from inconsistent segmentation, while a visual difference can reflect illumination or seasonal variation. Each track therefore checks for both semantic and visual change (Fig.~\ref{fig:architecture}c). In \textsc{Sparse}, a footprint residual already identifies where the binary foreground differs across dates. In \textsc{Dense} and \textsc{Diffuse}, a candidate can include both changed and unchanged pixels, so TRACE evaluates the strength of both cues over the candidate.

\textbf{Regional Evidence Fusion.} The \textsc{Dense} and \textsc{Diffuse} tracks apply the same scoring function independently to their respective candidates. Let $\bar t=3-t$ denote the other date and $\Phi=(\Phi_1,\Phi_2)$ a pair of category response maps. At each pixel $x$, the directional semantic gain measures how much the current response exceeds the strongest nearby response at the other date,
\begin{equation}
G_t(\Phi;x)=\bigl[\Phi_t(x)-\widetilde\Phi_{\bar t}(x)\bigr]_+,
\label{eq:regional_gain}
\end{equation}
where $\widetilde{\Phi}_{\bar t}$ is the locally max-pooled response and $[z]_+=\max(z,0)$. Local pooling allows a small displacement of an unchanged target. Evaluating both directions captures appearances ($t=2$) and disappearances ($t=1$).

Let $\langle f\rangle_C$ denote the spatial mean of $f$ over a candidate $C$ and $S$ a visual similarity map. TRACE averages semantic gain and visual divergence separately, then multiplies the two regional means,
\begin{equation}
\mathcal{Q}_t(C;\Phi,S)=
\langle G_t(\Phi)\rangle_C\,\langle 1-S\rangle_C.
\label{eq:decoupled_score}
\end{equation}
The two cues can thus support the same region even when their peaks occur at different pixels. In an oblique view, for example, the strongest semantic gain may lie on the roof of a new building while the largest visual difference lies along its facade. TRACE uses the regional score to select candidates, then removes overlapping pixels where both visual similarity and the opposite-date response indicate persistence.

\textbf{Foreground for discrete targets.} The \textsc{Sparse} and \textsc{Dense} tracks use the same foreground $B_t$ at a given confidence threshold. At $c_{\mathrm{low}}$, TRACE keeps $B_t=U_t(c_{\mathrm{low}})$ and $\Phi_t=r_{t,y}$ to preserve weak proposals. At $c_{\mathrm{high}}$, it contrasts the target $y$ with a background prompt $y_{\mathrm{bg}}$ to limit spillover onto neighboring surfaces. For either prompt $u$, let $r^{\mathrm{high}}_{t,u}$ denote the confidence-weighted response restricted to high-confidence proposals. The combined response is
\begin{equation}
L_{t,u}=p_{t,u}^{\mathrm{pres}}
\max\!\left(r^{\mathrm{high}}_{t,u}, S_{t,u}^{\mathrm{sem}}\right).
\label{eq:multihead_L}
\end{equation}
TRACE sets $\Phi_t=L_{t,y}$ and retains pixels satisfying $L_{t,y}(x)>L_{t,y_{\mathrm{bg}}}(x)$ within the active foreground to form $B_t$.

At $c_{\mathrm{high}}$, both discrete tracks further refine the verified regions with the pixel-level energy formulation of JIPS \citep[Eq.~(4)]{segearthov3}. Using the responses $L_{t,y}$ and the feature divergence in Eq.~\eqref{eq:deep_divergence}, we obtain
\begin{equation}
E=\max(L_{1,y},L_{2,y})\,|L_{2,y}-L_{1,y}|\,F_{\mathrm{deep}}.
\label{eq:j3_energy}
\end{equation}
An image-specific cutoff based on Otsu's method \citep{otsu} retains pixels where the semantic and visual changes coincide. This pixel-level check follows regional verification in \textsc{Dense} and residual verification in \textsc{Sparse}.

\subsubsection{Sparse Track for Isolated Discrete Objects}
\label{sec:sparse_track}
\label{sec:regime1}
\textbf{Footprint-level semantic disagreement.} The union of masks can preserve an isolated footprint even if its partition changes across dates. Let $B'_t\subseteq B_t$ be the foreground eligible for comparison. The binary counterpart of directional gain is $[\mathbf{1}_{B'_t}(x)-\mathbf{1}_{B_{\bar t}}(x)]_+$, where $\mathbf{1}$ denotes a set indicator. Residual Extraction takes the union of its support in both directions,
\begin{equation}
D=(B'_2\setminus B_1)\cup(B'_1\setminus B_2).
\label{eq:sparse_residual}
\end{equation}
Each component $C$ of $D$ already exhibits semantic disagreement. TRACE therefore tests visual persistence directly on the residual.

\textbf{Visual and geometric consistency.} A slight displacement of an unchanged roof can leave a narrow residual. The Multi-Scale Affinity Veto rejects residuals with high mean similarity $\langle S_{\mathrm{ms}}\rangle_C$. The Geometric Consistency Filter checks whether the opposite foreground accounts for the footprint.

At $c_{\mathrm{high}}$, TRACE checks correspondence before residual extraction. It measures the fraction of each component $C$ of $B_t$ covered by the dilated foreground $\widetilde B_{\bar t}$ at the other date,
\begin{equation}
\operatorname{cov}(C,\widetilde B_{\bar t})
=\frac{|C\cap\widetilde B_{\bar t}|}{|C|},
\label{eq:component_coverage}
\end{equation}
and excludes well-covered components from $B'_t$. Buffering tolerates small shifts, and the union allows multiple fragments to account for a single roof. At $c_{\mathrm{low}}$, $B'_t=B_t$. TRACE instead matches components by intersection over union (IoU) across dates and removes residuals that intersect matched footprints after the affinity check.

\subsubsection{Dense Track for Crowded or Oblique Objects}
\label{sec:dense_track}
\label{sec:regime2}
\textbf{Object-level candidate construction.} When adjacent roofs merge or the viewing angle shifts a roof relative to its facade, a narrow residual can misrepresent the extent of change. Region Extraction retains each instance proposal at $c_{\mathrm{low}}$ or each connected foreground component at $c_{\mathrm{high}}$ as a candidate $C$. The Cross-Temporal Veto excludes regions already covered by the opposite foreground using Eq.~\eqref{eq:component_coverage}. TRACE uses the unbuffered foreground at $c_{\mathrm{low}}$ to preserve small proposals and the buffered foreground at $c_{\mathrm{high}}$ to tolerate displacement.

\textbf{Object-level verification.} For each remaining object, Regional Evidence Fusion evaluates $\mathcal{Q}_t(C;\Phi,S_{\mathrm{ms}})$ in Eq.~\eqref{eq:decoupled_score}. Here $\Phi_t$ is the query response $r_{t,y}$ at $c_{\mathrm{low}}$ or the combined response $L_{t,y}$ at $c_{\mathrm{high}}$. Multi-scale similarity captures structural correspondence across the object.

\subsubsection{Diffuse Track for Amorphous Land Cover}
\label{sec:diffuse_track}
\label{sec:regime3}
\textbf{Semantic support expansion.} A continuous patch may extend beyond all instance masks. Dual-Head Expansion adds connected regions from the dense semantic map weighted by the square root of concept presence. TRACE rescales the weighted map and combines it with the instance response,
\begin{equation}
\begin{aligned}
\widetilde S_{t,y}(x) &\propto S_{t,y}^{\mathrm{sem}}(x)\sqrt{p_{t,y}^{\mathrm{pres}}},\\
R_{t,y}(x) &= \max\!\left(r_{t,y}(x),\widetilde S_{t,y}(x)\right).
\end{aligned}
\label{eq:stuff_field}
\end{equation}
The expanded response $R_y=(R_{1,y},R_{2,y})$ allows the regional score to capture semantic gain beyond the instance masks.

\textbf{Patch-level verification.} Fragmentation Awareness adjusts spatial tolerance according to the number of foreground components across both dates. In fragmented scenes, TRACE increases the buffer in Eq.~\eqref{eq:component_coverage} to tolerate boundary shifts and raises the minimum retained patch area to suppress isolated slivers.

For patches that pass the coverage check, Regional Evidence Fusion evaluates $\mathcal{Q}_t(C;R_y,S_{\mathrm{deep}})$ using the same product of regional means as in \textsc{Dense}. The expanded response captures gains outside instance masks, while the deepest features help limit sensitivity to seasonal texture differences.

\subsection{Geography-Aware Multi-Concept Transition Coupling}
\label{sec:coupling}
When one land-cover class replaces another, the gain and loss occupy the same location. For example, a new roof may delineate the loss of vegetation more precisely than the vegetation masks themselves. GeoMTC uses this correspondence as additional evidence when both classes are queried (Fig.~\ref{fig:architecture}d). Because a query set may omit one side of a transition, a missing counterpart alone does not invalidate an independently verified change.

Let $M_i$ be the independently verified mask for class $y_i$. For cross-class comparison, $R_{t,y_i}$ denotes the original query response $r_{t,y_i}$ for discrete targets (Eq.~\eqref{eq:query_field}) or the expanded response for diffuse targets (Eq.~\eqref{eq:stuff_field}). Within $M_i$, the sign of $\Delta_i=R_{2,y_i}-R_{1,y_i}$ indicates a gain or loss. A transition between two queried classes should give rise to spatially coincident shifts of opposite signs.

\textbf{Cross-class propagation.} GeoMTC selects anchors from queries routed to \textsc{Dense} at $c_{\mathrm{high}}$, where verified regions carry both object-level support (Eq.~\eqref{eq:decoupled_score}) and pixel-level transition support (Eq.~\eqref{eq:j3_energy}). For an anchor of class $y_i$, let $t=2$ for a gain and $t=1$ for a loss. At each anchor pixel $x$, GeoMTC identifies the strongest alternative class at the other date,
\begin{equation}
j^*(x)=\arg\max_{j\ne i} R_{\bar t,y_j}(x),
\label{eq:transition_class}
\end{equation}
and propagates $x$ to the mask of $y_{j^*}$ if that class is active at $\bar t$ and its response shifts in the opposite direction. Locations outside the vicinity of existing detections of $y_{j^*}$ require stronger evidence of this shift.

\textbf{Transition-guided refinement.} Evidence can also flow back to the anchor class. Recovery revisits proposals obtained before background contrast and restores regions supported by both an opposite-direction change in another class and deep feature divergence $F_{\mathrm{deep}}$. For non-anchor classes with fragmented masks, Suppression removes an isolated region only when it lacks both a nearby opposite-direction change and independent regional support from $\mathcal{Q}_t(C;R_{y_i},S_{\mathrm{deep}})$.

Algorithm~\ref{alg:trace} summarizes the procedure. Single queries bypass GeoMTC, and joint queries reuse the image features computed for independent verification.

\begin{algorithm}[!htb]
\caption{Overall Inference Procedure of TRACE}
\label{alg:trace}
\footnotesize
\begin{algorithmic}[1]
\REQUIRE Image pairs $\mathcal{X}$, queried categories $\mathcal{Y}$, frozen SAM\,3 model.
\ENSURE Change masks $M_k^{(m)}$ for each pair and query.
\STATE \textbf{(a) Multi-Head Evidence Extraction}
\STATE Extract query responses and masks on unlabeled probe pairs.
\STATE \textbf{(b) Visual-Geometric APS}
\FOR{each category $y_k\in\mathcal{Y}$}
    \STATE Estimate coverage and geometry from the probe responses.
    \STATE Select $(c_{y_k}^*,\operatorname{Track}(y_k))$ as in Fig.~\ref{fig:aps_observables_routing}b.
\ENDFOR
\STATE \textbf{(c) Regime-Adaptive Tri-Track Verification}
\FOR{each image pair $m$}
    \STATE Encode each date once and share features across queries.
    \FOR{each category $y_k\in\mathcal{Y}$}
        \STATE Use $c_{y_k}^*$ to obtain proposals for both dates.
        \IF{$\operatorname{Track}(y_k)=\textsc{Sparse}$}
            \STATE Extract and verify footprint residuals (Section~\ref{sec:sparse_track}).
        \ELSE
            \STATE Build object regions (\textsc{Dense}) or expanded patches (\textsc{Diffuse}) and check coverage by Eq.~\eqref{eq:component_coverage}.
            \STATE Use $(\Phi,S_{\mathrm{ms}})$ for \textsc{Dense} or $(R_{y_k},S_{\mathrm{deep}})$ for \textsc{Diffuse}.
            \STATE Apply Regional Evidence Fusion (Eq.~\eqref{eq:decoupled_score}) and prune persistent pixels.
        \ENDIF
        \STATE Combine both directions and apply Eq.~\eqref{eq:j3_energy} if $c_{y_k}^*=c_{\mathrm{high}}$.
        \STATE Store the independent change mask $M_k^{(m)}$.
    \ENDFOR
    \STATE \textbf{(d) Geography-Aware Multi-Concept Transition Coupling}
    \IF{$K>1$}
        \STATE Propagate anchor changes to classes with opposite shifts using Eq.~\eqref{eq:transition_class}.
        \STATE Refine masks using cross-class and visual evidence.
    \ENDIF
\ENDFOR
\end{algorithmic}
\end{algorithm}

\section{Experiments}
\label{sec:experiments}

\subsection{Experimental Setup}
\label{sec:setup}

\subsubsection{Datasets}
\label{sec:datasets}

We evaluate TRACE on five public benchmarks with ground sampling distances (GSDs) ranging from $0.2$ to $3.0\,\mathrm{m/pixel}$. For building change detection, WHU-CD \citep{whucd} provides aerial imagery of Christchurch, New Zealand, at $0.2\,\mathrm{m}$ GSD. Its test split comprises $270$ non-overlapping pairs of $512\times512$ tiles. LEVIR-CD \citep{levircd} covers $20$ urban areas in Texas at $0.5\,\mathrm{m}$ GSD, and LEVIR+-CD extends the urban coverage at the same resolution. We divide each test scene pair into four non-overlapping pairs of $512\times512$ tiles. This yields $512$ tile pairs from $128$ scene pairs on LEVIR-CD and $1{,}392$ from $348$ on LEVIR+-CD. S2Looking \citep{s2looking} provides $1{,}000$ test pairs of $1024\times1024$ satellite images at $0.5$ to $0.8\,\mathrm{m}$ GSD. Its off-nadir views introduce parallax and partial occlusion, making it particularly challenging to distinguish building changes from apparent displacements. To evaluate semantic changes across six land-cover categories, we use SECOND \citep{second}, which contains $1{,}694$ test pairs of $512\times512$ images at $0.5$ to $3.0\,\mathrm{m}$ GSD. We evaluate all six categories (building, tree, water, low vegetation, non-vegetated surface, and playground) on every pair, yielding $10{,}164$ category--pair evaluations.

\subsubsection{Comparative Methods}
\label{sec:comparative_methods}

We compare TRACE with $14$ baselines, including six unsupervised change detectors, five multi-model OVCD pipelines, and three single-model detectors.

\begin{itemize}
\setlength{\itemsep}{2pt}
\setlength{\parsep}{0pt}
\item CVA \citep{cva} measures the magnitude of the spectral difference vector at each pixel to distinguish changed from unchanged areas.
\item IRMAD \citep{irmad} iteratively estimates canonical correlations between the two images, giving greater weight to pixels likely to be unchanged.
\item PCA-Kmeans \citep{pcakmeans} projects local patches of the difference image onto principal components and clusters the resulting features into changed and unchanged groups.
\item ISFA \citep{isfa} iteratively reweights pixels to learn linear features that remain stable over unchanged areas. Large temporal differences in these features indicate change.
\item DSFA \citep{dsfa} uses two neural networks to learn nonlinear representations in which slow feature analysis suppresses variation over unchanged pixels.
\item DCVA \citep{dcva} selects features from multiple layers of a pretrained convolutional network and combines their temporal differences into a change vector at each pixel.
\item UCD-SCM \citep{ucdscm} fuses multi-scale features to delineate change boundaries and uses semantic attention derived from CLIP to suppress false detections.
\item I-M-C \citep{dynamicearth} is the Identify--Mask--Compare variant of DynamicEarth. It locates the queried objects at each date, segments them, and compares their masks across dates.
\item M-C-I \citep{dynamicearth} is the Mask--Compare--Identify variant of DynamicEarth. It generates class-agnostic masks, detects changed regions, and then assigns them to categories.
\item OpenDPR \citep{opendpr} assigns categories to candidate changes by matching them to visual prototypes extracted from images generated by a diffusion model.
\item AdaptOVCD \citep{adaptovcd} aligns image radiometry across dates, adapts the threshold for feature differences to the scene, and filters candidates using semantic and spatial cues.
\item AnyChange-H \citep{anychange} compares SAM embeddings within each proposed mask across dates to identify regions whose visual content has changed.
\item OmniOVCD \citep{omniovcd} fuses instance masks, semantic predictions, and concept presence scores from SAM\,3. For each date, it checks whether a component at the other date covers enough of the candidate region.
\item SegEarth-OV3 v2 (JIPS) \citep{segearthov3} verifies changes at both the instance and pixel levels. It retains pixels that pass both an instance coverage test using dilated masks and a change test based on class probabilities and visual feature differences.
\end{itemize}

For each baseline, we use the default parameter settings of its official implementation during inference.

\subsubsection{Evaluation Metrics}
\label{sec:evaluation_metrics}

For each category, a pixel is positive if the category is present at exactly one of the two dates. We sum true positives ($\mathrm{TP}$), false positives ($\mathrm{FP}$), and false negatives ($\mathrm{FN}$) over all image pairs in the test split before computing precision (Prec.) and recall (Rec.) as
\begin{equation}
\label{eq:precision_recall}
\mathrm{Prec.}=\frac{\mathrm{TP}}{\mathrm{TP}+\mathrm{FP}},\qquad
\mathrm{Rec.}=\frac{\mathrm{TP}}{\mathrm{TP}+\mathrm{FN}}.
\end{equation}
From the same counts, we compute the intersection over union (IoU) and F1 score as
\begin{equation}
\label{eq:iou_f1}
\begin{aligned}
\mathrm{IoU} &= \frac{\mathrm{TP}}{\mathrm{TP}+\mathrm{FP}+\mathrm{FN}},\\[3pt]
\mathrm{F1} &= \frac{2\mathrm{TP}}{2\mathrm{TP}+\mathrm{FP}+\mathrm{FN}}.
\end{aligned}
\end{equation}

For multi-class change detection, let $C$ denote the number of categories evaluated across the test split. We compute mean IoU (mIoU) and mean F1 (mF1) as unweighted averages of the class-wise scores,
\begin{equation}
\label{eq:class_means}
\mathrm{mIoU}=\frac{1}{C}\sum_{j=1}^{C}\mathrm{IoU}_{j},\qquad
\mathrm{mF1}=\frac{1}{C}\sum_{j=1}^{C}\mathrm{F1}_{j}.
\end{equation}
Here, $j$ indexes the evaluated categories. We average over all $C$ categories regardless of how many queries $K$ are processed jointly.
We report scores as percentages and differences in percentage points (pp).

\subsubsection{Implementation Details}
\label{sec:implementation_details}

We run TRACE on an NVIDIA A100 GPU with $40\,\mathrm{GB}$ of memory. We use the frozen SAM\,3 image checkpoint \citep{sam3} with one text prompt per category. For each query, APS starts with a deterministic sample of $10$ unlabeled image pairs and draws additional pairs if there are too few valid proposals. APS selects a confidence threshold and a verification track once per query and applies both to the entire test split.

Across all input resolutions, we set the candidate confidence thresholds to $c_{\mathrm{low}}=0.15$ and $c_{\mathrm{high}}=0.35$. The routing thresholds remain fixed at $\tau=0.12$ and $\tau_{\mathrm{inst}}=0.10$. For both \textsc{Sparse} and \textsc{Dense} at $c_{\mathrm{high}}$, we apply Otsu's method \citep{otsu} to the transition energy in Eq.~\eqref{eq:j3_energy} to obtain a cutoff for each pair. TRACE uses a single configuration across all five benchmarks without dataset-specific adjustment. Upon publication, we will release the full implementation and configuration at \url{https://github.com/yangzy1217/TRACE}.

\begin{table*}[pos=t]
\centering
\caption{Building change detection results on four benchmarks ($\%$). Bold and underlined values denote the best and second-best scores in each column, respectively.}
\label{tab:building}
\footnotesize
\renewcommand{\arraystretch}{0.97}
\setlength{\tabcolsep}{3.0pt}
\resizebox{\textwidth}{!}{%
\begin{tabular}{l|cccc|cccc|cccc|cccc}
\toprule
\multirow{2}{*}{Method} & \multicolumn{4}{c|}{WHU-CD} & \multicolumn{4}{c|}{LEVIR-CD} & \multicolumn{4}{c|}{LEVIR+-CD} & \multicolumn{4}{c}{S2Looking} \\
& Prec. & Rec. & IoU & F1 & Prec. & Rec. & IoU & F1 & Prec. & Rec. & IoU & F1 & Prec. & Rec. & IoU & F1 \\
\midrule
\multicolumn{17}{l}{\textit{Traditional \& deep unsupervised change detectors}} \\
CVA \citep{cva} & 8.54 & 50.36 & 7.87 & 14.60 & 5.13 & 34.30 & 4.67 & 8.93 & 5.65 & 42.42 & 5.25 & 9.97 & 2.14 & 46.50 & 2.09 & 4.09 \\
IRMAD \citep{irmad} & 6.97 & 15.42 & 5.04 & 9.60 & 7.53 & 14.00 & 5.15 & 9.79 & 6.76 & 15.58 & 4.95 & 9.43 & 9.16 & 20.64 & 6.77 & 12.69 \\
PCA-Kmeans \citep{pcakmeans} & 8.97 & 54.37 & 8.34 & 15.40 & 5.26 & 33.51 & 4.76 & 9.09 & 5.82 & 41.33 & 5.38 & 10.20 & 2.39 & 51.69 & 2.34 & 4.58 \\
ISFA \citep{isfa} & 12.04 & 34.92 & 9.83 & 17.90 & 6.69 & 17.00 & 5.05 & 9.61 & 7.29 & 23.10 & 5.86 & 11.08 & 8.22 & 22.96 & 6.44 & 12.10 \\
DSFA \citep{dsfa} & 14.80 & 76.30 & 14.20 & 24.80 & 8.60 & 41.90 & 7.70 & 14.20 & 7.86 & 43.37 & 7.13 & 13.31 & 3.40 & 38.40 & 3.20 & 6.30 \\
DCVA \citep{dcva} & 11.61 & 43.09 & 10.07 & 18.30 & 24.20 & 26.90 & 14.60 & 25.50 & 9.22 & 20.53 & 6.79 & 12.72 & 1.80 & 42.40 & 1.80 & 3.50 \\
\midrule
\multicolumn{17}{l}{\textit{Training-free multi-foundation-model OVCD pipelines}} \\
UCD-SCM \citep{ucdscm} & 16.39 & 81.46 & 15.80 & 27.29 & 18.35 & 35.65 & 13.79 & 24.23 & 16.68 & 59.51 & 14.98 & 26.06 & 5.10 & \textbf{77.05} & 5.03 & 9.57 \\
I-M-C \citep{dynamicearth} & 80.30 & 71.70 & 60.97 & 75.76 & 56.54 & 81.24 & 50.01 & 66.68 & 67.54 & 76.19 & 55.77 & 71.61 & \textbf{58.63} & 4.61 & 4.47 & 8.56 \\
M-C-I \citep{dynamicearth} & 54.69 & 65.23 & 42.35 & 59.50 & 33.95 & 73.35 & 30.22 & 46.41 & 33.49 & 73.93 & 29.95 & 46.10 & 38.22 & 38.76 & 23.83 & 38.49 \\
OpenDPR \citep{opendpr} & 70.32 & 68.03 & 52.85 & 69.15 & 52.80 & 74.80 & 44.80 & 61.90 & 39.72 & 79.91 & 36.12 & 53.07 & 29.25 & 55.82 & 23.75 & 38.39 \\
AdaptOVCD \citep{adaptovcd} & 75.31 & 51.01 & 43.70 & 60.82 & 39.16 & 63.78 & 32.03 & 48.52 & 47.97 & 77.03 & 41.97 & 59.12 & 42.89 & 36.16 & 24.41 & 39.24 \\
\midrule
\multicolumn{17}{l}{\textit{Training-free single-model detectors}} \\
AnyChange-H \citep{anychange} & 12.24 & 80.57 & 11.89 & 21.25 & 20.45 & 81.01 & 19.52 & 32.66 & 12.18 & 83.22 & 11.89 & 21.25 & 6.92 & \underline{72.16} & 6.74 & 12.62 \\
OmniOVCD \citep{omniovcd} & 79.66 & 81.40 & 67.39 & 80.52 & 74.51 & \underline{87.80} & 67.52 & 80.60 & 63.03 & \textbf{90.91} & 59.29 & 74.44 & 32.50 & 48.91 & 24.26 & 39.05 \\
SegEarth-OV3 (JIPS) \citep{segearthov3} & \underline{86.90} & \underline{88.43} & \underline{78.03} & \underline{87.66} & \underline{81.49} & \textbf{89.38} & \underline{74.30} & \underline{85.25} & \underline{73.52} & \underline{87.43} & \underline{66.49} & \underline{79.87} & \underline{52.23} & 45.76 & \underline{32.26} & \underline{48.78} \\
\textbf{TRACE (Ours)} & \textbf{90.21} & \textbf{88.83} & \textbf{81.02} & \textbf{89.51} & \textbf{86.22} & 86.42 & \textbf{75.93} & \textbf{86.32} & \textbf{78.21} & 85.15 & \textbf{68.83} & \textbf{81.53} & 51.56 & 56.33 & \textbf{36.83} & \textbf{53.84} \\
\bottomrule
\end{tabular}%
}
\end{table*}

\subsection{Building Change Detection Results}
\label{sec:building_results}
TRACE achieves the highest F1 and IoU on all four building benchmarks, with JIPS ranking second on both metrics (Table~\ref{tab:building}). The main improvement over JIPS is in precision on WHU-CD and the two LEVIR benchmarks and in recall on S2Looking.

\subsubsection{Isolated Buildings on WHU-CD}
\label{sec:results_whu}

TRACE achieves $89.51\%$ F1 on WHU-CD, exceeding JIPS by $1.85$~pp. Precision increases from $86.90\%$ to $90.21\%$, while recall rises from $88.43\%$ to $88.83\%$. The yellow boxes in the top half of Fig.~\ref{fig:vis_whulevir} highlight errors within and along the edges of large roofs. In the first row, OmniOVCD and JIPS miss almost the entire main roof. TRACE recovers its footprint and the two smaller structures to its right. In the next two rows, the JIPS masks contain gaps within the roofs, while the TRACE masks are more complete. The fourth row illustrates a different error. OmniOVCD extends the change mask onto the adjacent roof at the lower right, whereas TRACE largely preserves the boundary between the two roofs.

\subsubsection{Clustered Buildings on the LEVIR Benchmarks}
\label{sec:results_levir}

Compared with JIPS, TRACE improves precision by $4.73$~pp on LEVIR-CD and $4.69$~pp on LEVIR+-CD, with recall decreasing by $2.96$ and $2.28$~pp, respectively. The resulting F1 scores reach $86.32\%$ and $81.53\%$, gains of $1.07$ and $1.66$~pp.

\begin{figure*}[pos=t]
\centering
\comparisonpanel{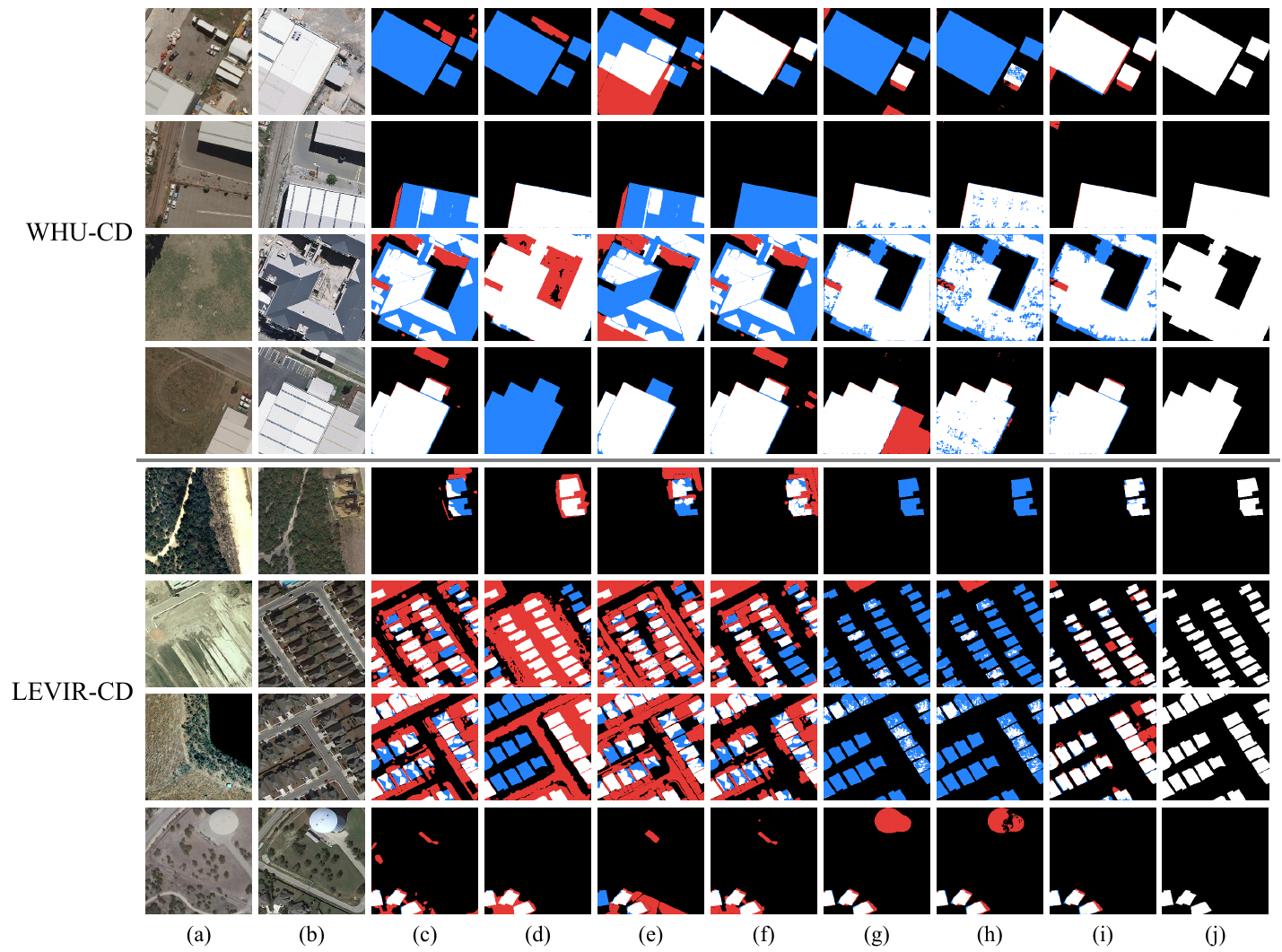}{1371}{buildingROI}{black!80}%
  {155.7,276.5,397.3,518.3,639.1,760.1,881.4,1002.2,1123.1,1243.9}{%
  \compareROI{4}{14}{88}{105}     
  \compareROI{20}{185}{82}{239}   
  \compareROI{9}{265}{57}{321}    
  \compareROI{69}{427}{111}{481}  
  \compareROI{74}{504}{111}{561}  
  \compareROI{27}{638}{91}{712}   
  \compareROI{10}{780}{68}{843}   
  \compareROI{48}{867}{100}{900}  
}
\caption{Building change detection on WHU-CD (top) and LEVIR-CD (bottom). (a) and (b) show the input images at $T_1$ and $T_2$. (c)--(i) show M-C-I, I-M-C, OpenDPR, AdaptOVCD, OmniOVCD, JIPS, and TRACE, respectively. (j) shows the ground truth. In (c)--(i), white, black, red, and blue denote true positives, true negatives, false positives, and false negatives, respectively. In each row, yellow dashed boxes mark the same area across all columns.}
\label{fig:vis_whulevir}
\end{figure*}

In the first LEVIR-CD example in Fig.~\ref{fig:vis_whulevir}, TRACE detects both buildings at the upper right that OmniOVCD and JIPS miss. The next two rows show newly built residential blocks. Within the boxed areas, several multi-model methods mark parts of the streets as changed, while OmniOVCD and JIPS miss many roofs. TRACE separates most adjacent houses, although some errors remain along roof edges. In the last row, both SAM\,3 baselines flag the circular structure near the top of the image. TRACE leaves it unmarked while detecting the small buildings along the lower edge.

The first two LEVIR+-CD examples in Fig.~\ref{fig:vis_levirpluss2l} show false alarms over existing houses and playing fields. TRACE largely avoids these errors. The lower two examples highlight the gaps between parallel buildings and the opening within a larger building complex. TRACE preserves these gaps more clearly than methods whose predictions extend across the intervening space.

\subsubsection{Off-Nadir Buildings on S2Looking}
\label{sec:results_s2looking}

On S2Looking, TRACE improves recall over JIPS from $45.76\%$ to $56.33\%$ ($+10.57$~pp) at a precision cost of $0.67$~pp. F1 increases by $5.06$~pp to $53.84\%$, the largest gain among the four building benchmarks.

\begin{figure*}[pos=t]
\centering
\comparisonpanel{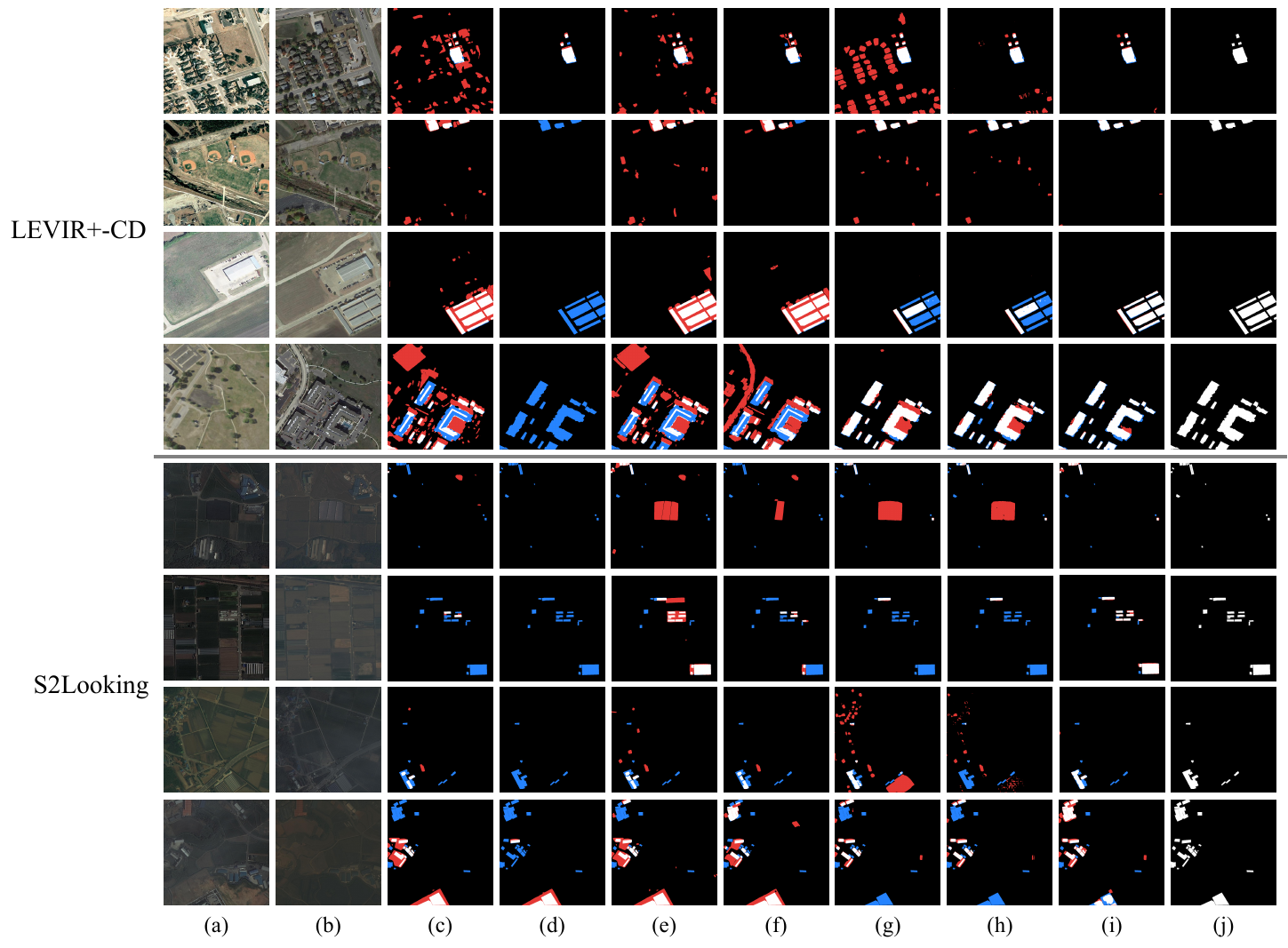}{1391}{buildingROI}{black!80}%
  {176.5,297.3,418.3,539.1,660.1,780.9,901.9,1022.8,1143.6,1264.4}{%
  \compareROI{4}{33}{64}{98}      
  \compareROI{45}{153}{101}{201}  
  \compareROI{59}{306}{111}{361}  
  \compareROI{49}{421}{105}{480}  
  \compareROI{39}{533}{82}{571}   
  \compareROI{77}{708}{111}{732}  
  \compareROI{5}{818}{40}{853}    
  \compareROI{4}{867}{38}{901}    
}
\caption{Building change detection on LEVIR+-CD (top) and S2Looking (bottom). (a) and (b) show the input images at $T_1$ and $T_2$. (c)--(i) show M-C-I, I-M-C, OpenDPR, AdaptOVCD, OmniOVCD, JIPS, and TRACE, respectively. (j) shows the ground truth. In (c)--(i), white, black, red, and blue denote true positives, true negatives, false positives, and false negatives, respectively. In each row, yellow dashed boxes mark the same area across all columns.}
\label{fig:vis_levirpluss2l}
\end{figure*}

The boxed regions in the lower half of Fig.~\ref{fig:vis_levirpluss2l} show both false alarms and missed buildings under oblique viewing conditions. In the first S2Looking example, OmniOVCD and JIPS mark a rectangular field as changed, while TRACE leaves it unmarked. In the next two examples, TRACE recovers the large building at the lower right and the group of buildings at the lower left, respectively. In the last row, TRACE detects the change at the upper left despite the large difference in illumination, but its mask extends beyond the reference footprint. Several small, scattered changes also remain undetected.

\begin{table*}[pos=t]
\centering
\caption{Class-wise IoU and F1 on SECOND ($\%$). TRACE processes each category independently at $K=1$ and uses GeoMTC across all six categories at $K=6$. Class averages give equal weight to each category. Bold and underlined values denote the best and second-best distinct scores, respectively.}
\label{tab:second}
\footnotesize
\renewcommand{\arraystretch}{0.98}
\setlength{\tabcolsep}{2.3pt}
\resizebox{\textwidth}{!}{%
\begin{tabular}{l|cc|cc|cc|cc|cc|cc|cc}
\toprule
\multirow{2}{*}{Method} & \multicolumn{2}{c|}{Building} & \multicolumn{2}{c|}{Tree} & \multicolumn{2}{c|}{Water} & \multicolumn{2}{c|}{Low Veg.} & \multicolumn{2}{c|}{Non-veg.\ Surf.} & \multicolumn{2}{c|}{Playground} & \multicolumn{2}{c}{\textbf{Class Avg.}} \\
& IoU & F1 & IoU & F1 & IoU & F1 & IoU & F1 & IoU & F1 & IoU & F1 & IoU & F1 \\
\midrule
\multicolumn{15}{l}{\textit{Traditional \& deep unsupervised change detectors}} \\
CVA \citep{cva} & 15.82 & 27.32 & 3.03 & 5.89 & 0.74 & 1.47 & 10.75 & 19.42 & 17.34 & 29.55 & 0.34 & 0.67 & 8.00 & 14.05 \\
IRMAD \citep{irmad} & 17.74 & 30.13 & 2.34 & 4.57 & 0.51 & 1.01 & 7.28 & 13.57 & 13.14 & 23.23 & 0.61 & 1.22 & 6.94 & 12.29 \\
PCA-Kmeans \citep{pcakmeans} & 16.66 & 28.56 & 3.10 & 6.02 & 0.76 & 1.52 & 10.99 & 19.80 & 17.94 & 30.43 & 0.35 & 0.69 & 8.30 & 14.50 \\
ISFA \citep{isfa} & 19.25 & 32.29 & 2.30 & 4.49 & 0.73 & 1.44 & 7.52 & 14.00 & 14.41 & 25.19 & 0.60 & 1.18 & 7.47 & 13.10 \\
DSFA \citep{dsfa} & 17.35 & 29.57 & 2.01 & 3.95 & 0.73 & 1.46 & 8.08 & 14.95 & 15.85 & 27.36 & 0.73 & 1.44 & 7.46 & 13.12 \\
DCVA \citep{dcva} & 22.09 & 36.19 & 3.33 & 6.45 & 1.10 & 2.18 & 14.44 & 25.24 & 21.81 & 35.81 & 0.57 & 1.13 & 10.56 & 17.83 \\
\midrule
\multicolumn{15}{l}{\textit{Training-free multi-foundation-model OVCD pipelines}} \\
UCD-SCM \citep{ucdscm} & 22.67 & 36.96 & 2.32 & 4.53 & 0.81 & 1.60 & 10.35 & 18.76 & 18.38 & 31.05 & 0.65 & 1.29 & 9.20 & 15.70 \\
I-M-C \citep{dynamicearth} & 31.92 & 48.39 & 10.47 & 18.95 & 13.24 & 23.38 & 0.40 & 0.80 & 0.00 & 0.00 & 27.96 & 43.70 & 14.00 & 22.54 \\
M-C-I \citep{dynamicearth} & 36.96 & 53.98 & 6.37 & 11.99 & 10.18 & 18.49 & 23.08 & 37.51 & 17.07 & 29.16 & 21.50 & 35.39 & 19.20 & 31.09 \\
OpenDPR \citep{opendpr} & 46.78 & 63.74 & 16.16 & 27.82 & 22.72 & 37.03 & 23.85 & 38.51 & \underline{33.37} & \underline{50.04} & \underline{29.36} & \underline{45.39} & 28.71 & 43.76 \\
AdaptOVCD \citep{adaptovcd} & 46.47 & 63.46 & 12.70 & 22.55 & 23.35 & 37.86 & 22.11 & 36.21 & \textbf{34.04} & \textbf{50.79} & 25.58 & 40.74 & 27.37 & 41.93 \\
\midrule
\multicolumn{15}{l}{\textit{Training-free single-model detectors}} \\
AnyChange-H \citep{anychange} & 26.22 & 41.54 & 3.90 & 7.50 & 1.11 & 2.20 & 14.18 & 24.83 & 24.16 & 38.91 & 0.52 & 1.03 & 11.68 & 19.34 \\
OmniOVCD \citep{omniovcd} & 44.29 & 61.39 & 16.18 & 27.86 & 21.22 & 35.01 & 24.45 & 39.29 & 27.67 & 43.35 & 26.96 & 42.47 & 26.79 & 41.56 \\
SegEarth-OV3 (JIPS) \citep{segearthov3} & 50.13 & 66.78 & 15.74 & 27.20 & 14.47 & 25.28 & 21.70 & 35.66 & 21.30 & 35.12 & 11.94 & 21.33 & 22.55 & 35.23 \\
\textbf{TRACE (Ours, $K=1$ Single-Query)} & \underline{50.76} & \underline{67.34} & \underline{20.06} & \underline{33.42} & \textbf{25.56} & \textbf{40.71} & \underline{28.71} & \underline{44.61} & 29.87 & 46.00 & \textbf{40.94} & \textbf{58.09} & \underline{32.65} & \underline{48.36} \\
\textbf{TRACE (Ours, $K=6$ Coupled SCD)} & \textbf{56.33} & \textbf{72.06} & \textbf{21.43} & \textbf{35.29} & \underline{25.50} & \underline{40.63} & \textbf{29.39} & \textbf{45.43} & 32.64 & 49.21 & \textbf{40.94} & \textbf{58.09} & \textbf{34.37} & \textbf{50.12} \\
\bottomrule
\end{tabular}%
}
\end{table*}

\subsection{Multi-Class Semantic Change Detection on SECOND}
\label{sec:second_results}
Table~\ref{tab:second} reports class-wise results for independent queries ($K=1$) and joint queries with GeoMTC ($K=6$). Figure~\ref{fig:vis_second} shows individual class masks above the divider and combined predictions below it.

\subsubsection{Independent Queries}
\label{sec:results_independent}

With independent queries, TRACE achieves $48.36\%$ mF1 and $32.65\%$ mIoU. Its mF1 exceeds that of OpenDPR, the strongest multi-model baseline, by $4.60$~pp and that of OmniOVCD, the strongest single-model baseline, by $6.80$~pp. The largest class-wise gain is on playgrounds, where TRACE reaches $58.09\%$ F1 compared with $45.39\%$ for OpenDPR.

The dark red boxes in the first two rows of Fig.~\ref{fig:vis_second} highlight contrasting errors. In the building example, OmniOVCD and JIPS flag several parallel strips at the lower left. TRACE avoids these false detections and recovers the main roof, although it misses a narrow strip beside it. In the playground example, all six baselines shown miss the smaller playground on the right. TRACE detects both playgrounds, but the smaller mask is incomplete.

The remaining single-class rows show how the extent of the predicted changes varies with land cover. TRACE recovers the leftmost pond in the water example and preserves the narrow gaps between ponds. The boxes in the tree and low vegetation rows highlight finer structures that remain difficult to delineate. The tree mask breaks along the narrow strip on the left, and the low vegetation mask misses part of the extension on the right. For non-vegetated surface, TRACE covers most of the adjoining parcels, whereas several baselines detect only narrow strips.

\subsubsection{Joint Queries}
\label{sec:results_joint}

Using the same image features, GeoMTC raises mF1 by $1.76$~pp to $50.12\%$ and mIoU from $32.65\%$ to $34.37\%$. Building and non-vegetated surface gain the most in F1 ($4.72$ and $3.21$~pp), followed by tree ($1.87$~pp) and low vegetation ($0.82$~pp). Playground F1 remains unchanged, and water F1 decreases slightly from $40.71\%$ to $40.63\%$. For non-vegetated surface, TRACE still trails AdaptOVCD ($49.21\%$ vs.\ $50.79\%$ F1).

\begin{figure*}[pos=t]
\centering
\comparisonpanel{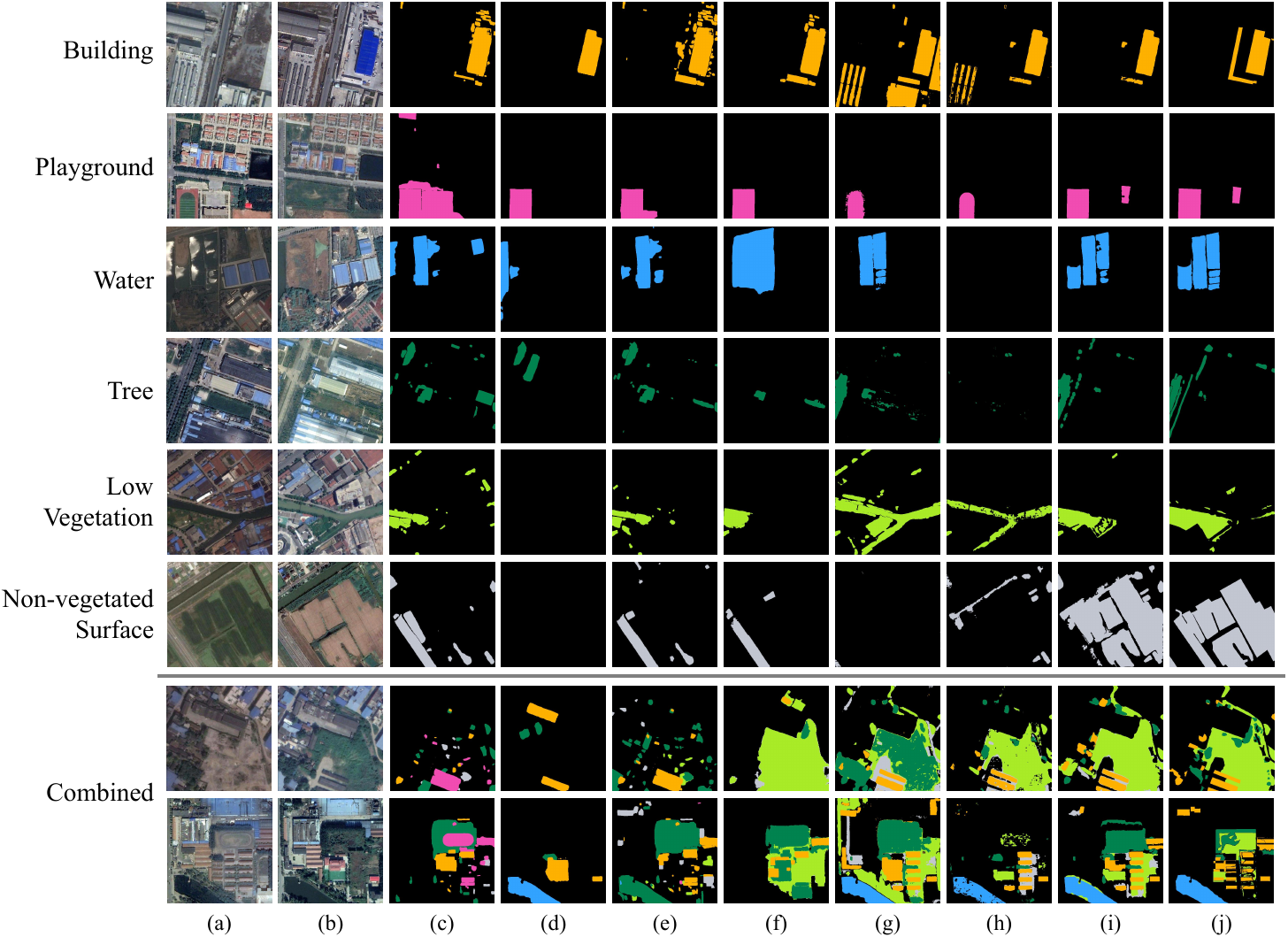}{1397}{semanticROI}{white}%
  {180.5,301.6,422.6,543.5,664.4,785.3,906.3,1027.1,1147.9,1268.7}{%
  \compareROI{4}{60}{40}{112}     
  \compareROI{59}{192}{89}{229}   
  \compareROI{4}{280}{30}{323}    
  \compareROI{5}{389}{41}{458}    
  \compareROI{70}{534}{110}{573}  
  \compareROI{33}{635}{105}{705}  
  \compareROI{35}{813}{87}{855}   
  \compareROI{43}{887}{98}{930}   
}
\caption{Semantic change masks on SECOND. (a) and (b) show the input images at $T_1$ and $T_2$. (c)--(i) show M-C-I, I-M-C, OpenDPR, AdaptOVCD, OmniOVCD, JIPS, and TRACE, respectively. (j) shows the ground truth. The first six rows show Building (gold), Playground (pink), Water (blue), Tree (dark green), Low Vegetation (lime), and Non-vegetated Surface (gray). The last two rows combine all six classes. TRACE uses $K=1$ above the divider and $K=6$ below it. Black denotes no change. In each row, dark red dashed boxes mark the same area across all columns.}
\label{fig:vis_second}
\end{figure*}

The dark red boxes in the last two rows of Fig.~\ref{fig:vis_second} highlight two aspects of joint prediction. In the first scene, TRACE delineates the parallel building footprints along the lower edge of a large patch of low vegetation. In the second, TRACE captures the extent of the central vegetation patch but assigns most of it to trees, whereas low vegetation dominates the reference mask. The water boundary at the lower left and the row of buildings on the right are more clearly resolved.

\subsection{Ablation Studies}
\label{sec:ablation}
We hold the APS-selected track and confidence threshold fixed for each query and vary the verification steps applied to its candidates. For \textsc{Sparse}, we examine visual affinity and geometric consistency on footprint residuals. For \textsc{Dense} and \textsc{Diffuse}, we test how Regional Evidence Fusion (Eq.~\eqref{eq:decoupled_score}) complements the geometric checks on objects and land-cover patches, respectively. We evaluate each track with independent queries ($K=1$) and assess GeoMTC separately on SECOND.

\begin{table*}[pos=t]
\centering
\caption{Ablation of the \trackname{Sparse} track ($\%$). The best value in each column is shown in bold.}
\label{tab:abl_sparse}
\footnotesize
\renewcommand{\arraystretch}{1.05}
\setlength{\tabcolsep}{6.0pt}
\begin{tabular}{ccc|cccc|cccc}
\toprule
\multirow{2}{*}{\shortstack{Residual\\Extraction}} & \multirow{2}{*}{\shortstack{Multi-Scale\\Affinity Veto}} & \multirow{2}{*}{\shortstack{Geometric\\Consistency Filter}} & \multicolumn{4}{c|}{WHU-CD} & \multicolumn{4}{c}{SECOND-Playground} \\
& & & Prec. & Rec. & IoU & F1 & Prec. & Rec. & IoU & F1 \\
\midrule
\checkmark &  &  & 68.54 & \textbf{93.21} & 65.28 & 78.99 & 47.93 & \textbf{53.33} & 33.77 & 50.49 \\
\checkmark & \checkmark &  & 72.45 & 92.99 & 68.70 & 81.45 & 65.99 & 49.96 & 39.73 & 56.87 \\
\checkmark &  & \checkmark & 87.16 & 89.04 & 78.71 & 88.09 & 52.54 & 53.24 & 35.95 & 52.89 \\
\midrule
\checkmark & \checkmark & \checkmark & \textbf{90.21} & 88.83 & \textbf{81.02} & \textbf{89.51} & \textbf{69.39} & 49.96 & \textbf{40.94} & \textbf{58.09} \\
\bottomrule
\end{tabular}
\end{table*}

\subsubsection{Sparse Track}
\label{sec:ablation_sparse}

\begin{figure}[pos=t]
\centering
\comparisonpanel{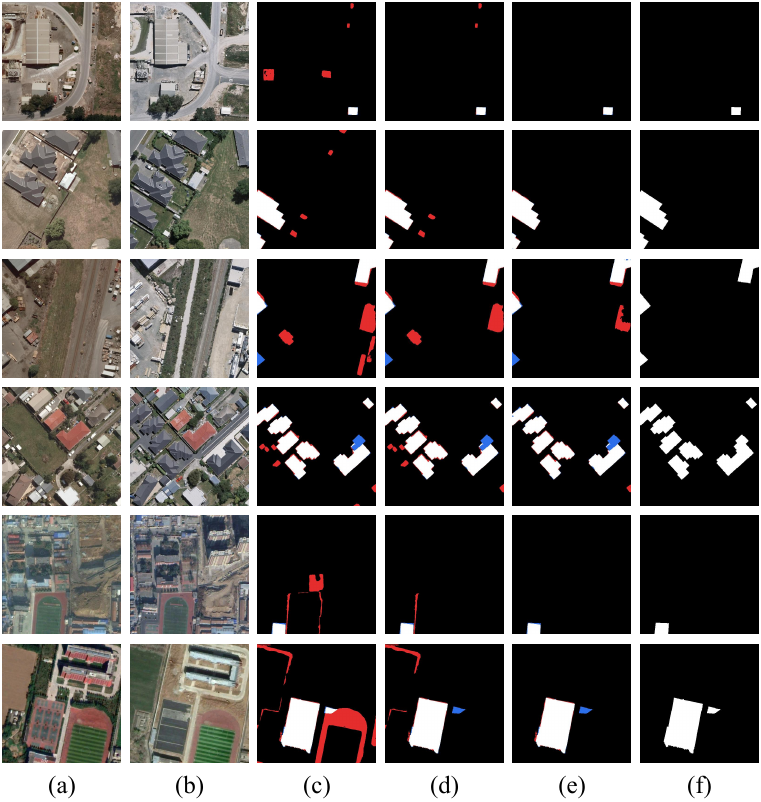}{730}{buildingROI}{black!80}%
  {2.2,124.8,247.2,369.6,492,614.4}{%
  \compareROI{4}{55}{30}{86}      
  \compareROI{22}{198}{55}{235}   
  \compareROI{12}{307}{46}{341}   
  \compareROI{4}{414}{30}{455}    
  \compareROI{39}{540}{76}{581}   
  \compareROI{59}{672}{110}{727}  
}
\caption{Ablation of the \trackname{Sparse} track. (a) $T_1$ image, (b) $T_2$ image, (c) Residual Extraction, (d) $+$ Multi-Scale Affinity Veto, (e) $+$ Geometric Consistency Filter (final mask), and (f) ground truth. In (c)--(e), white, black, red, and blue denote true positives, true negatives, false positives, and false negatives, respectively. Yellow dashed boxes mark the same area across each row.}
\label{fig:abl_sparse}
\end{figure}

On WHU-CD, the Geometric Consistency Filter accounts for most of the improvement over Residual Extraction (Table~\ref{tab:abl_sparse}). Adding this filter alone raises F1 from $78.99\%$ to $88.09\%$, compared with $81.45\%$ for the Multi-Scale Affinity Veto alone. In Fig.~\ref{fig:abl_sparse}, the isolated false detection on the left of the first row disappears in (d) with the affinity veto. In rows two to four, small residuals remain in (d) but disappear in (e) when both checks are enabled. The nearby building outlines remain largely intact.

On SECOND-Playground, the affinity veto contributes more than the geometric filter when each is used alone ($56.87\%$ vs.\ $52.89\%$ F1). The veto raises precision from $47.93\%$ to $65.99\%$, and adding the geometric filter brings it to $69.39\%$ at unchanged recall. In the last two rows of Fig.~\ref{fig:abl_sparse}, the veto removes much of the false response around the running tracks. The full track removes the thin boundary in the fifth row but misses a small change beside the main playground in the last row. Combining both checks yields the highest F1 on WHU-CD ($89.51\%$) and SECOND-Playground ($58.09\%$).

\begin{table*}[pos=t]
\centering
\caption{Ablation of the \trackname{Dense} track ($\%$). The best value in each column is shown in bold.}
\label{tab:abl_dense}
\footnotesize
\renewcommand{\arraystretch}{1.05}
\setlength{\tabcolsep}{6.0pt}
\begin{tabular}{ccc|cccc|cccc}
\toprule
\multirow{2}{*}{\shortstack{Region\\Extraction}} & \multirow{2}{*}{\shortstack{Cross-Temporal\\Veto}} & \multirow{2}{*}{\shortstack{Regional\\Evidence Fusion}} & \multicolumn{4}{c|}{LEVIR-CD} & \multicolumn{4}{c}{S2Looking} \\
& & & Prec. & Rec. & IoU & F1 & Prec. & Rec. & IoU & F1 \\
\midrule
\checkmark &  &  & 80.94 & \textbf{86.91} & 72.14 & 83.82 & 8.77 & \textbf{76.86} & 8.54 & 15.74 \\
\checkmark & \checkmark &  & 83.21 & 85.02 & 72.57 & 84.11 & 10.22 & 72.35 & 9.84 & 17.91 \\
\checkmark &  & \checkmark & 84.24 & 86.32 & 74.32 & 85.27 & 41.40 & 58.15 & 31.90 & 48.37 \\
\midrule
\checkmark & \checkmark & \checkmark & \textbf{86.22} & 86.42 & \textbf{75.93} & \textbf{86.32} & \textbf{51.56} & 56.33 & \textbf{36.83} & \textbf{53.84} \\
\bottomrule
\end{tabular}
\end{table*}

\subsubsection{Dense Track}
\label{sec:ablation_dense}

On S2Looking, Region Extraction yields $76.86\%$ recall but only $8.77\%$ precision (Table~\ref{tab:abl_dense}). Rejecting objects already covered at the other date raises F1 from $15.74\%$ to $17.91\%$. Regional Evidence Fusion alone yields $48.37\%$ F1 by scoring each object using directional semantic gain and multi-scale visual divergence. Adding the Cross-Temporal Veto to this configuration increases precision from $41.40\%$ to $51.56\%$ and F1 to $53.84\%$, with recall declining from $58.15\%$ to $56.33\%$.

\begin{figure}[pos=t]
\centering
\comparisonpanel{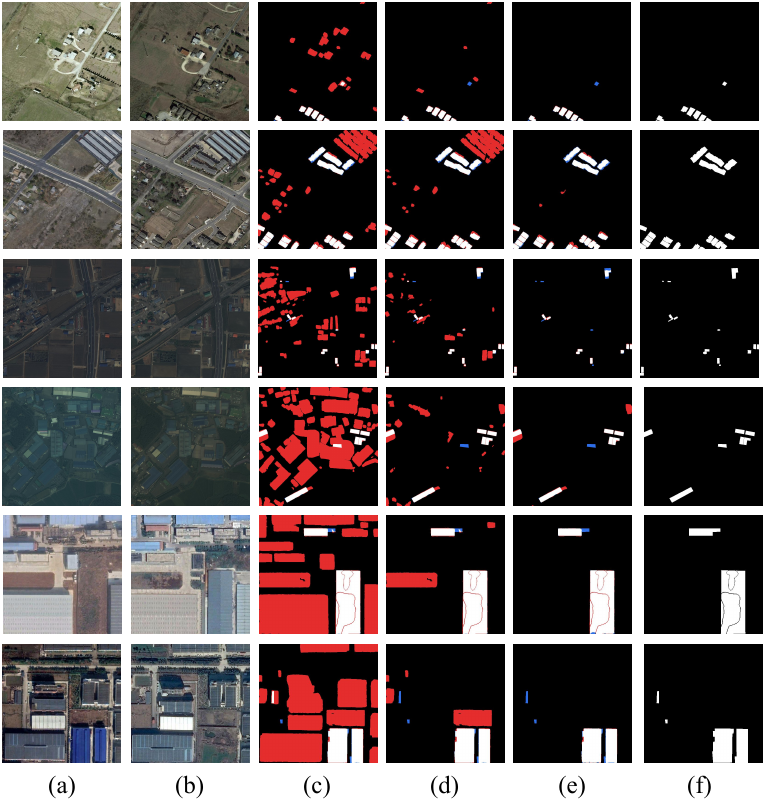}{733}{buildingROI}{black!80}%
  {2.5,125,247.6,369.8,492.1,614.5}{%
  \compareROI{24}{16}{98}{69}     
  \compareROI{68}{129}{110}{162}  
  \compareROI{5}{257}{55}{319}    
  \compareROI{27}{394}{89}{455}   
  \compareROI{4}{541}{62}{572}    
  \compareROI{58}{674}{109}{704}  
}
\caption{Progressive ablation of the \trackname{Dense} track. (a) $T_1$ image, (b) $T_2$ image, (c) Region Extraction, (d) $+$ Cross-Temporal Veto, (e) $+$ Regional Evidence Fusion (final mask), and (f) ground truth. In (c)--(e), white, black, red, and blue denote true positives, true negatives, false positives, and false negatives, respectively. Yellow dashed boxes mark the same area across each row.}
\label{fig:abl_dense}
\end{figure}

The yellow boxes in Fig.~\ref{fig:abl_dense}(c)--(e) illustrate the errors that remain after the coverage check. The Cross-Temporal Veto removes most scattered detections in the first row and many responses over persistent roofs in rows three and four. The cluster at the upper right in row two and the horizontal regions in the last two rows survive this check. Regional Evidence Fusion removes these false detections in (e). In the last row, it retains both changed roofs below the box, although two small changes on the left remain undetected.

On LEVIR-CD, the Cross-Temporal Veto improves F1 by $0.29$~pp when added to Region Extraction alone ($83.82\%$ to $84.11\%$). With Regional Evidence Fusion enabled, the same check adds $1.05$~pp ($85.27\%$ to $86.32\%$). The full track improves F1 by $2.50$~pp over Region Extraction.

\begin{table*}[pos=t]
\centering
\caption{Ablation of the \trackname{Diffuse} track ($\%$). The best value in each column is shown in bold.}
\label{tab:abl_diffuse}
\footnotesize
\renewcommand{\arraystretch}{1.05}
\setlength{\tabcolsep}{6.0pt}
\begin{tabular}{ccc|cccc|cccc}
\toprule
\multirow{2}{*}{\shortstack{Dual-Head\\Expansion}} & \multirow{2}{*}{\shortstack{Fragmentation\\Awareness}} & \multirow{2}{*}{\shortstack{Regional\\Evidence Fusion}} & \multicolumn{4}{c|}{SECOND-Tree} & \multicolumn{4}{c}{SECOND-LowVeg} \\
& & & Prec. & Rec. & IoU & F1 & Prec. & Rec. & IoU & F1 \\
\midrule
\checkmark &  &  & 17.54 & \textbf{62.78} & 15.89 & 27.42 & 35.32 & \textbf{53.56} & 27.04 & 42.57 \\
\checkmark & \checkmark &  & 21.10 & 55.36 & 18.03 & 30.55 & 37.52 & 50.79 & 27.51 & 43.16 \\
\checkmark &  & \checkmark & 22.33 & 54.90 & 18.87 & 31.75 & 40.77 & 45.72 & 27.47 & 43.10 \\
\midrule
\checkmark & \checkmark & \checkmark & \textbf{25.01} & 50.35 & \textbf{20.06} & \textbf{33.42} & \textbf{45.40} & 43.86 & \textbf{28.71} & \textbf{44.61} \\
\bottomrule
\end{tabular}
\end{table*}

\subsubsection{Diffuse Track}
\label{sec:ablation_diffuse}

The \textsc{Diffuse} track applies Regional Evidence Fusion to the patches obtained by Dual-Head Expansion. Here the score combines gain in the expanded semantic response with visual divergence at the deepest feature level (Table~\ref{tab:abl_diffuse}). For tree, adding fusion alone raises F1 from $27.42\%$ to $31.75\%$. Fragmentation Awareness further raises it to $33.42\%$. For low vegetation, either step alone adds less than $0.6$~pp. Together they raise precision from $35.32\%$ to $45.40\%$ while reducing recall from $53.56\%$ to $43.86\%$, for a net F1 gain of $2.04$~pp.

\begin{figure}[pos=t]
\centering
\comparisonpanel{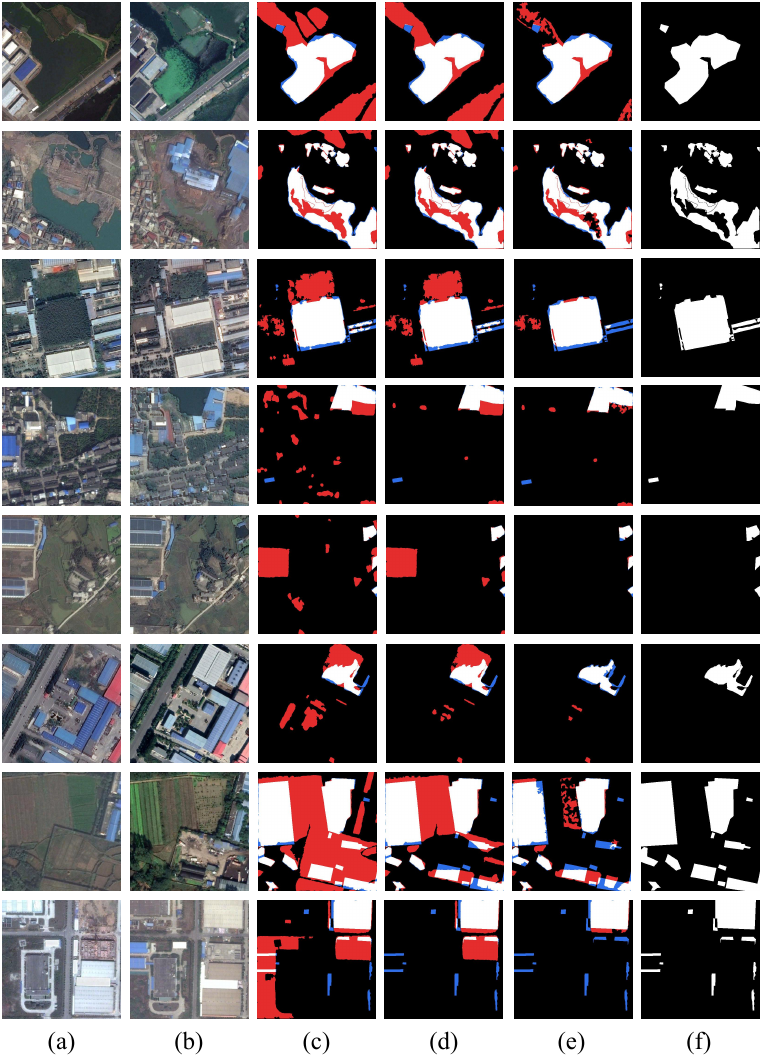}{732}{buildingROI}{black!80}%
  {1.8,124.3,247,369.5,492.2,614.9}{%
  \compareROI{4}{6}{52}{44}       
  \compareROI{44}{182}{93}{233}   
  \compareROI{24}{255}{79}{297}   
  \compareROI{5}{376}{63}{432}    
  \compareROI{4}{517}{41}{564}    
  \compareROI{54}{622}{109}{667}  
  \compareROI{25}{746}{69}{811}   
  \compareROI{67}{894}{110}{931}  
}
\caption{Progressive ablation of the \trackname{Diffuse} track. (a) $T_1$ image, (b) $T_2$ image, (c) Dual-Head Expansion, (d) $+$ Fragmentation Awareness, (e) $+$ Regional Evidence Fusion (final mask), and (f) ground truth. In (c)--(e), white, black, red, and blue denote true positives, true negatives, false positives, and false negatives, respectively. Yellow dashed boxes mark the same area across each row.}
\label{fig:abl_diffuse}
\end{figure}

The boxed regions in Fig.~\ref{fig:abl_diffuse}(c)--(e) illustrate how the two steps affect patches of different sizes. Fragmentation Awareness removes many scattered false positives in the fourth row and reduces the excess area around the central patch in the first row. Larger false responses persist in (d), including the rectangular patches in rows five and eight. Regional Evidence Fusion removes both in (e). In rows two and seven, it also removes part of the false connection between neighboring parcels. The seventh row illustrates the cost in recall, as parts of the smaller parcels below the box are lost.

\begin{table*}[pos=t]
\centering
\caption{Ablation of GeoMTC on SECOND ($\%$). Best scores are in bold except where all variants tie.}
\label{tab:abl_geomtc}
\footnotesize
\renewcommand{\arraystretch}{1.05}
\setlength{\tabcolsep}{6.0pt}
\begin{tabular}{ccc|cccccc|cc}
\toprule
\multirow{2}{*}{\shortstack{Cross-Class\\Propagation}} & \multirow{2}{*}{Recovery} & \multirow{2}{*}{Suppression} & \multicolumn{6}{c|}{SECOND: Class-wise F1} & \multicolumn{2}{c}{Mean} \\
& & & Building & Tree & Water & LowVeg & Surface & Playground & mIoU & mF1 \\
\midrule
 &  &  & 67.34 & 33.42 & 40.71 & 44.61 & 46.00 & 58.09 & 32.65 & 48.36 \\
\midrule
 & \checkmark & \checkmark & \textbf{72.09} & 34.79 & \textbf{41.03} & 44.98 & 46.20 & 58.09 & 33.87 & 49.53 \\
\checkmark &  & \checkmark & 67.34 & \textbf{35.29} & 40.63 & \textbf{45.43} & \textbf{49.21} & 58.09 & 33.44 & 49.33 \\
\checkmark & \checkmark &  & 72.06 & 33.90 & 40.33 & 45.10 & 48.91 & 58.09 & 34.07 & 49.73 \\
\midrule
\checkmark & \checkmark & \checkmark & 72.06 & \textbf{35.29} & 40.63 & \textbf{45.43} & \textbf{49.21} & 58.09 & \textbf{34.37} & \textbf{50.12} \\
\bottomrule
\end{tabular}
\end{table*}

\subsubsection{GeoMTC}
\label{sec:ablation_geomtc}

Table~\ref{tab:abl_geomtc} compares full GeoMTC with variants that omit Cross-Class Propagation or one of the two operations in Transition-Guided Refinement. Removing propagation lowers F1 for non-vegetated surface by $3.01$~pp but improves water F1 by $0.40$~pp. Removing recovery causes the largest drop in mF1 ($0.79$~pp). Only building F1 changes, falling from $72.06\%$ to the independent-query result of $67.34\%$. Removing suppression affects trees most, reducing F1 by $1.39$~pp. Playground F1 remains at $58.09\%$ across all variants. Full GeoMTC achieves the highest mF1 ($50.12\%$) and mIoU ($34.37\%$).

\subsection{APS Routing and Robustness}
\label{sec:aps_audit}

\begin{table*}[pos=t]
\centering
\caption{Fixed versus adaptive verification ($K=1$). Scores are F1 (mF1 on SECOND) in $\%$. The best non-oracle value in each column is shown in bold.}
\label{tab:aps_fixed}
\footnotesize
\renewcommand{\arraystretch}{1.05}
\begin{tabular*}{\textwidth}{@{\extracolsep{\fill}}l|ccccc|c@{}}
\toprule
Strategy & WHU-CD & LEVIR-CD & LEVIR+-CD & S2Looking & SECOND & Avg. \\
\midrule
\trackname{Sparse} ($c_{\mathrm{low}}$) & 77.47 & 79.02 & 67.19 & 39.63 & 42.75 & 61.21 \\
\trackname{Sparse} ($c_{\mathrm{high}}$) & \textbf{89.51} & 86.27 & 80.53 & \textbf{54.46} & 33.97 & 68.95 \\
\trackname{Dense} ($c_{\mathrm{low}}$) & 82.85 & 83.81 & 76.34 & 53.84 & 31.93 & 65.75 \\
\trackname{Dense} ($c_{\mathrm{high}}$) & 88.62 & \textbf{86.32} & \textbf{81.53} & 52.18 & 35.36 & 68.80 \\
\trackname{Diffuse} ($c_{\mathrm{low}}$) & 83.95 & 82.29 & 74.63 & 48.30 & 47.96 & 67.43 \\
\midrule
\textbf{Adaptive APS} & \textbf{89.51} & \textbf{86.32} & \textbf{81.53} & 53.84 & \textbf{48.36} & \textbf{71.91} \\
\midrule
\textit{Oracle (test labels)} & 89.51 & 86.32 & 81.53 & 54.46 & 48.59 & 72.08 \\
\bottomrule
\end{tabular*}
\end{table*}

\subsubsection{Fixed versus Adaptive Verification}
\label{sec:aps_comparison}

We compare APS with five fixed configurations, each using one confidence threshold and one verification track for all ten benchmark--category combinations (Table~\ref{tab:aps_fixed}). Under independent querying, the best fixed configuration overall, \textsc{Sparse} at $c_{\mathrm{high}}$, trails APS by only $0.11$~pp in mean F1 across the four building benchmarks. On SECOND, however, it achieves $33.97\%$ mF1. Conversely, \textsc{Diffuse} at $c_{\mathrm{low}}$ is the strongest fixed configuration on SECOND ($47.96\%$ mF1) but trails APS on all four building benchmarks. APS reaches $48.36\%$ mF1 on SECOND and a five-benchmark average of $71.91\%$, exceeding the best fixed average by $2.96$~pp.

For each benchmark--category combination, the oracle uses test labels to select the highest-scoring configuration among the five candidates. APS matches the oracle on eight of the ten combinations. The exceptions are S2Looking and SECOND-Building, where the respective F1 gaps are $0.62$ and $1.37$~pp.

Averaging over the six classes on SECOND gives a gap of $0.23$~pp in mF1. Across the five benchmarks, the mean and maximum gaps between APS and the oracle are $0.17$ and $0.62$~pp, respectively. Among the five fixed configurations, \textsc{Diffuse} at $c_{\mathrm{low}}$ has the smallest maximum gap, falling $6.90$~pp short of the oracle on LEVIR+-CD.

\begin{table}[pos=t]
\centering
\caption{APS routing decisions. Check marks indicate agreement across splits and dashes denote skipped tests.}
\label{tab:aps_audit}
\footnotesize
\renewcommand{\arraystretch}{1.02}
\setlength{\tabcolsep}{3.4pt}
\resizebox{\columnwidth}{!}{%
\begin{tabular}{l|ccc|cc}
\toprule
Test cohort & $\mathcal{D}$ & $\mathcal{O}_{\mathrm{low}}$ & $\mathcal{I}(c^*)$ & Track / $c^*$ & Split match \\
\midrule
WHU-CD & 0.0313 & 0.1728 & 0.2523 & \trackname{Sparse} / $c_{\mathrm{high}}$ & \checkmark \\
LEVIR-CD & 0.0385 & 0.1492 & 0.0659 & \trackname{Dense} / $c_{\mathrm{high}}$ & \checkmark \\
LEVIR+-CD & 0.0385 & 0.1715 & 0.0699 & \trackname{Dense} / $c_{\mathrm{high}}$ & \checkmark \\
SECOND-Building & 0.0446 & 0.2230 & 0.0726 & \trackname{Dense} / $c_{\mathrm{high}}$ & \checkmark \\
\midrule
SECOND-Playground & 0.0765 & 0.0068 & 0.7455 & \trackname{Sparse} / $c_{\mathrm{low}}$ & \checkmark \\
S2Looking & 0.0716 & 0.0891 & 0.0095 & \trackname{Dense} / $c_{\mathrm{low}}$ & \checkmark \\
\midrule
SECOND-Water & 0.2117 & --- & --- & \trackname{Diffuse} / $c_{\mathrm{low}}$ & \checkmark \\
SECOND-Tree & 0.1855 & --- & --- & \trackname{Diffuse} / $c_{\mathrm{low}}$ & \checkmark \\
SECOND-LowVeg & 0.1358 & --- & --- & \trackname{Diffuse} / $c_{\mathrm{low}}$ & \checkmark \\
SECOND-Surface & 0.1617 & --- & --- & \trackname{Diffuse} / $c_{\mathrm{low}}$ & \checkmark \\
\bottomrule
\end{tabular}%
}
\end{table}

\subsubsection{Routing across Datasets and Categories}
\label{sec:aps_decisions}

For the same building query, APS selects three different configurations across the four building benchmarks (Table~\ref{tab:aps_audit}). Following the selection process in Fig.~\ref{fig:aps_observables_routing}b, occupancy above $0.10$ leads to $c_{\mathrm{high}}$ on WHU-CD and both LEVIR benchmarks. At that threshold, instanceability reaches $0.2523$ on WHU-CD but only $0.0659$ and $0.0699$ on LEVIR-CD and LEVIR+-CD, respectively. APS thus selects \textsc{Sparse} for WHU-CD and \textsc{Dense} for both LEVIR benchmarks. On S2Looking, low occupancy ($0.0891$) leads to $c_{\mathrm{low}}$, where low instanceability ($0.0095$) again favors \textsc{Dense}.

On SECOND, all three tracks are selected within the same image collection. Diffuseness ranges from $0.1358$ to $0.2117$ for water, tree, low vegetation, and non-vegetated surface. All four scores exceed $\tau=0.12$, so APS selects \textsc{Diffuse} at $c_{\mathrm{low}}$ for these queries. Buildings have higher estimated occupancy than playgrounds ($0.2230$ vs.\ $0.0068$) but lower instanceability at their selected thresholds ($0.0726$ vs.\ $0.7455$). APS assigns buildings to \textsc{Dense} at $c_{\mathrm{high}}$ and playgrounds to \textsc{Sparse} at $c_{\mathrm{low}}$. Only the building query therefore supplies anchors for GeoMTC on SECOND.

\subsubsection{Scene Extent and Track Selection}
\label{sec:aps_extent}

Changing the image extent can alter the confidence threshold while preserving the track. On LEVIR-CD, moving from $512\times512$ tiles to full $1024\times1024$ scenes reduces $\mathcal{O}_{\mathrm{low}}$ from $0.1492$ to $0.0689$. APS switches from $c_{\mathrm{high}}$ to $c_{\mathrm{low}}$ but retains \textsc{Dense}, with $\mathcal{I}(c^*)=0.0097$ on full scenes.

To examine the effect of the track at a fixed confidence threshold, we switch only the playground query from \textsc{Sparse} to \textsc{Diffuse} at $c_{\mathrm{low}}$. Playground F1 falls from $58.09\%$ to $54.88\%$ under independent querying. With all six queries, the same intervention reduces mF1 from $50.12\%$ to $49.43\%$.

\subsubsection{Split and Threshold Sensitivity}
\label{sec:aps_sensitivity}

APS selects the same threshold and track on disjoint splits for all ten combinations (Table~\ref{tab:aps_audit}). The highest diffuseness among discrete queries is $0.0765$, and the lowest among diffuse queries is $0.1358$. Thus, any $\tau\in[0.077,0.135]$ preserves the first decision. For the discrete queries, the largest occupancy below the default cutoff is $0.0891$ and the smallest above it is $0.1492$. All six instanceability scores also lie outside this gap. Varying $\tau_{\mathrm{inst}}$ alone within $[0.090,0.149]$ therefore leaves both the confidence thresholds and tracks unchanged. Across random draws of $10$ unlabeled pairs, mean test F1 shifts by at most $0.47$~pp.

\subsection{Computational Efficiency}
\label{sec:efficiency}

\begin{table}[pos=t]
\centering
\caption{Computational efficiency and accuracy. Bold and underlined values denote the best and second-best results, respectively.}
\label{tab:efficiency}
\footnotesize
\renewcommand{\arraystretch}{1.02}
\setlength{\tabcolsep}{3.2pt}
\resizebox{\columnwidth}{!}{%
\begin{tabular}{l|c|cc|c}
\toprule
Method & Backbones & Peak VRAM & Latency & SECOND \\
& (\# Models) & (GiB) & (ms / pair) & mF1 (\%) \\
\midrule
M-C-I \citep{dynamicearth} & 2 & 6.90 & 2008 & 31.09 \\
I-M-C \citep{dynamicearth} & 3 & 13.60 & 1742 & 22.54 \\
OpenDPR \citep{opendpr} & 3 & 7.20 & 1075 & \underline{43.76} \\
AdaptOVCD \citep{adaptovcd} & 3 & 10.32 & 4433 & 41.93 \\
\midrule
OmniOVCD \citep{omniovcd} & 1 (SAM\,3) & \underline{5.28} & \textbf{475} & 41.56 \\
SegEarth-OV3 (JIPS) \citep{segearthov3} & 1 (SAM\,3) & \underline{5.28} & 568 & 35.23 \\
\textbf{TRACE (Ours)} & \textbf{1 (SAM\,3)} & \textbf{4.13} & \underline{556} & \textbf{50.12} \\
\bottomrule
\end{tabular}%
}
\end{table}

\begin{figure}[pos=t]
\centering
\includegraphics[width=\columnwidth]{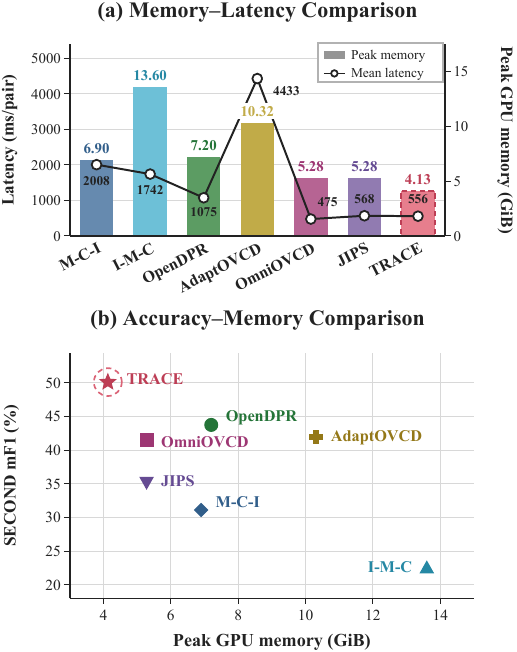}
\caption{(a) Peak GPU memory (bars, right axis) and mean latency per pair (line, left axis) for $512\times512$ inputs. (b) SECOND mF1 from Table~\ref{tab:second} versus peak GPU memory.}
\label{fig:efficiency_scaling}
\end{figure}

\subsubsection{Peak GPU Memory and Inference Latency}
\label{sec:efficiency_memory}

Figure~\ref{fig:efficiency_scaling}(a) compares peak GPU memory and mean latency for $512\times512$ inputs on one NVIDIA A100 at batch size one (Table~\ref{tab:efficiency}). TRACE has the lowest peak GPU memory usage of the seven methods at $4.13\,\mathrm{GiB}$, saving $1.15\,\mathrm{GiB}$ ($21.8\%$) relative to both OmniOVCD and JIPS ($5.28\,\mathrm{GiB}$ each). During verification, TRACE shares image features across queries and computes the maximum in Eq.~\eqref{eq:query_field} in blocks, avoiding simultaneous storage of all upsampled query masks on the GPU.

OmniOVCD is the fastest at $475\,\mathrm{ms}$ per pair, followed by TRACE at $556\,\mathrm{ms}$ and JIPS at $568\,\mathrm{ms}$. TRACE latency excludes the one-time APS probe ($3.57\,\mathrm{s}$ in this test). The multi-model pipelines require both more memory ($6.90$ to $13.60\,\mathrm{GiB}$) and more time per pair ($1{,}075$ to $4{,}433\,\mathrm{ms}$) than any of the three SAM\,3 methods.

\subsubsection{Accuracy and Peak GPU Memory}
\label{sec:efficiency_accuracy}

Figure~\ref{fig:efficiency_scaling}(b) plots SECOND mF1 against peak GPU memory. TRACE occupies the upper-left corner, combining the highest mF1 ($50.12\%$) with the lowest memory use. Compared with OpenDPR, the most accurate multi-model pipeline, TRACE gains $6.36$~pp in mF1 while using $3.07\,\mathrm{GiB}$ less memory. Its mF1 advantage over OmniOVCD, the fastest method, is $8.56$~pp.

\section{Discussion}
\label{sec:discussion}

\subsection{Interaction between Confidence Threshold and Verification Track}
\label{sec:scaling}
On S2Looking, the choice of verification track depends on how TRACE constructs the foreground (Table~\ref{tab:aps_fixed}). At $c_{\mathrm{low}}$, \textsc{Dense} outperforms \textsc{Sparse} by $14.21$~pp in F1. At $c_{\mathrm{high}}$, \textsc{Sparse} leads by $2.28$~pp. Both tracks also use background contrast and pixel-level transition energy at $c_{\mathrm{high}}$ (Eq.~\eqref{eq:j3_energy}), so this comparison captures the combined effect of these changes.

At $c_{\mathrm{low}}$, small shifts in uncertain roof boundaries can produce spurious footprint residuals in \textsc{Sparse}. In \textsc{Dense}, Regional Evidence Fusion averages semantic gain and visual divergence separately over each object. A gain on the roof and a visual difference along the facade can therefore support the same change. Adding fusion alone to Region Extraction raises precision on S2Looking from $8.77\%$ to $41.40\%$ (Table~\ref{tab:abl_dense}). At $c_{\mathrm{high}}$, the additional checks can suppress spurious boundary responses in both tracks. Where only a small part of an object changes, testing the residual directly may then preserve evidence that averaging over the whole object would dilute.

The best configuration on S2Looking, \textsc{Sparse} at $c_{\mathrm{high}}$, yields only $33.97\%$ mF1 across the six classes on SECOND. APS selects \textsc{Dense} for buildings, \textsc{Sparse} for playgrounds, and \textsc{Diffuse} for the other four classes (Table~\ref{tab:aps_audit}). Although \textsc{Diffuse} uses the same regional score as \textsc{Dense}, it evaluates land-cover patches that can extend beyond instance masks. The playground comparison isolates the choice of track at a fixed confidence threshold. Switching from \textsc{Sparse} to \textsc{Diffuse} while keeping $c_{\mathrm{low}}$ reduces playground F1 by $3.21$~pp (Section~\ref{sec:aps_extent}).

The three approaches in Fig.~\ref{fig:paradigm} differ markedly on SECOND (Table~\ref{tab:second}). Both static single-backbone methods, JIPS ($35.23\%$ mF1) and OmniOVCD ($41.56\%$), trail the OpenDPR cascade ($43.76\%$). With adaptive verification on a single frozen SAM\,3 backbone, TRACE reaches $48.36\%$ mF1 even before cross-category coupling.

\subsection{When Cross-Category Evidence Helps}
\label{sec:transition_evidence}
When a new roof replaces vegetation, its footprint can help localize the vegetation loss through cross-class propagation. Conversely, vegetation loss accompanied by visual divergence can help recover a building proposal suppressed by background contrast.

On SECOND, only buildings supply anchors for GeoMTC because APS selects \textsc{Dense} at $c_{\mathrm{high}}$ for this class alone. Accordingly, removing recovery affects only building F1 (Table~\ref{tab:abl_geomtc}). Propagation benefits non-vegetated surface most but slightly degrades water detection. Water F1 rises from $40.71\%$ with independent queries to $41.03\%$ with refinement alone, then falls to $40.63\%$ with full coupling. The margin between the two strongest alternative classes in Eq.~\eqref{eq:transition_class} could help flag ambiguous transitions before propagation.

\subsection{Limitations and Future Directions}
\label{sec:limitations}
APS spreads the cost of probing across an image collection (Section~\ref{sec:efficiency}), but a small sample may miss uncommon views. On LEVIR-CD, tile extent affects the selected confidence threshold even when the track stays the same (Section~\ref{sec:aps_extent}). Grouping tiles by viewing geometry could improve routing in large mosaics at the cost of additional probing.

In a large patch, Regional Evidence Fusion may combine a semantic gain in one parcel with an unrelated texture change in another. Comparing the patch score with individual parcel scores could help distinguish such false alarms from offsets due to viewing geometry.

A single prompt may also miss some materials in a composite category. For non-vegetated surface, one could aggregate responses to material-specific sub-prompts such as bare soil and pavement at each date before verification. For vegetation, two optical observations may leave seasonal variation indistinguishable from lasting conversion. Additional dates could test whether the change persists, while radar observations could provide complementary evidence of structural change \citep{mmovseg}.

\section{Conclusion}
\label{sec:conclusion}
We presented \textbf{TRACE} for zero-tuning open-vocabulary change detection on a single frozen SAM\,3 backbone. For each query, APS selects a proposal confidence threshold and a verification track from unlabeled image pairs. \textsc{Sparse} verifies footprint residuals directly. \textsc{Dense} and \textsc{Diffuse} apply the same Regional Evidence Fusion score to object regions and land-cover patches, respectively.

Across five benchmarks, APS improved average F1 by $2.96$~pp over the best fixed configuration for independent queries. On SECOND, GeoMTC raised mF1 from $48.36\%$ to $50.12\%$ by linking gains and losses across classes without additional image encoding. TRACE achieved state-of-the-art results on all five benchmarks without dataset-specific tuning and had the lowest peak GPU memory usage among the methods profiled ($4.13\,\mathrm{GiB}$).

\section*{CRediT Authorship Contribution Statement}
\textbf{Zongyu Yang:} Conceptualization, Formal analysis, Investigation, Methodology, Software, Validation, Visualization, Writing -- original draft, Writing -- review \& editing.
\textbf{Haitao Li:} Data curation, Resources, Supervision, Writing -- review \& editing.
\textbf{Li Yan:} Supervision, Resources, Writing -- review \& editing.
\textbf{Yi Yang:} Conceptualization, Data curation, Investigation, Project administration, Writing -- review \& editing.
\textbf{Haozhu Kong:} Data curation, Formal analysis, Methodology, Visualization, Writing -- original draft.
\textbf{Haiyan Gu:} Data curation, Resources, Supervision, Writing -- review \& editing.

\section*{Declaration of Competing Interest}
The authors declare that they have no known competing financial interests or personal relationships that could have appeared to influence the work reported in this paper.

\section*{Data and Code Availability}
All datasets evaluated in this study (WHU-CD, LEVIR-CD, LEVIR+-CD, S2Looking, and SECOND) are publicly available benchmarks. The TRACE inference code, configuration, and evaluation scripts will be released upon publication at \url{https://github.com/yangzy1217/TRACE}.

\section*{Declaration of Generative AI Use}
In this work, generative AI tools were used solely for language editing and polishing. All AI-assisted text was carefully reviewed by the authors, who take full responsibility for the final content.

\bibliographystyle{cas-model2-names}
\bibliography{references}

\end{document}